\documentclass[10pt,onecolumn,letterpaper]{mc_nankai}
\usepackage[utf8]{inputenc}
\usepackage[T1]{fontenc}
\usepackage{calc}
\usepackage{longtable}
\usepackage{arydshln}
\usepackage{xurl}
\usepackage[nameinlink]{cleveref}

\newsavebox{\GeoTableBox}
\NewDocumentEnvironment{geotabular}{m m +b}{%
  \small
  \setlength{\tabcolsep}{0pt}%
  \sbox{\GeoTableBox}{\begin{tabular}{#2}#3\end{tabular}}%
  \setlength{\tabcolsep}{(\linewidth-\wd\GeoTableBox)/#1/2}%
  \ifdim\tabcolsep<0pt
    \PackageWarning{GeoExperts}{Table \thetable\space needs narrower columns}%
    \setlength{\tabcolsep}{0pt}%
  \fi
  \sbox{\GeoTableBox}{\begin{tabular}{#2}#3\end{tabular}}%
  \usebox{\GeoTableBox}%
}{}

\newsavebox{\GeoLeftCaption}
\newsavebox{\GeoRightCaption}

\newlength{\GeoLeftWidth}
\newlength{\GeoRightWidth}
\newlength{\GeoCaptionHeight}
\newlength{\GeoTableGap}
\crefname{figure}{Fig.}{Figs.}
\Crefname{figure}{Fig.}{Figs.}

\crefname{table}{Tab.}{Tabs.}
\Crefname{table}{Tab.}{Tabs.}

\crefname{equation}{Eq.}{Eqs.}
\Crefname{equation}{Eq.}{Eqs.}

\crefname{section}{Sec.}{Secs.}
\Crefname{section}{Sec.}{Secs.}

\crefname{subsection}{Sec.}{Secs.}
\Crefname{subsection}{Sec.}{Secs.}
\newcommand{\cmark}{\textcolor{green!50!black}{$\checkmark$}}
\titleformat*{\section}{\Large\bfseries\raggedright}
\titleformat*{\subsection}{\large\bfseries\raggedright}
\definecolor{GeoCite}{HTML}{165A98}
\hypersetup{
  citecolor=GeoCite,
  urlcolor=GeoCite,
  pdfauthor={Modi Jin, Chenyu Ge, Boyuan Sun, Ming-Ming Cheng, Qibin Hou},
  pdftitle={GeoExperts: Scaling Global Geocoding with Region-Aware LoRA Experts}}

\newcommand{\GeoResource}[3]{%
  \href{#3}{\raisebox{-0.27em}{\includegraphics[height=1.22em]{image/#1.pdf}}%
    \hspace{0.45em}\makebox[6.3em][l]{\textbf{#2}}\texttt{#3}}}
\renewcommand{\mcdatalist}{%
  \small\raggedright
  \setlength{\baselineskip}{13.1pt}%
  \vspace{-12.07pt}%
  \GeoResource{project-compass}{Project Page}{https://ghost233lism.github.io/GeoExperts-page/}\par
  \GeoResource{huggingface}{Model}{https://huggingface.co/ghost233lism/GeoExperts}\par
  \GeoResource{huggingface}{Dataset}{https://huggingface.co/datasets/ghost233lism/GeoMosaic}\par
  \vspace{-9pt}}

\title{GeoExperts: Scaling Global Geocoding with Region-Aware LoRA Experts}
\author[1]{Modi Jin}
\author[1]{Chenyu Ge}
\author[1]{Boyuan Sun}
\author[1,2]{Ming-Ming Cheng}
\author[1,2*]{Qibin Hou}
\affiliation[1]{VCIP, School of Computer Science, Nankai University}
\affiliation[2]{NKIARI, Shenzhen Futian}
\appto\affiliationlist{\\[0.2cm]%
  {\small\email{jin\_modi@mail.nankai.edu.cn}\qquad\email{houqb@nankai.edu.cn}}}

\abstract{
Geocoding means converting addresses or natural-language location descriptions into geographic coordinates and supports applications, such as map search, route planning, and logistics.
However, existing APIs are costly and impose substantial deployment overhead, while current models struggle to combine global coverage with robustness to complex inputs.
To address these issues, we propose GeoExperts, an efficient global geocoding framework that requires no external geographic resources at inference time.
To accommodate diverse address systems, GeoExperts adopts an expert specialization strategy.
It divides the world into regions based on address systems and trains specialized experts on a shared lightweight language model.
For address inputs, an address classification expert routes each request to the appropriate geocoding expert, which maps structured addresses directly to latitude and longitude.
For natural-language inputs, a semantic understanding expert converts text into normalized addresses, enabling unified support for standard addresses, address variants, and natural-language location queries.
We also introduce GeoMosaic, the first large-scale dataset designed for LLM-based geocoding without external resources, and GeoMosaic-Bench, which contains 40K samples and provides a unified evaluation of direct geocoding, input robustness, and semantic location reasoning.
On structured address evaluation, GeoExperts reduces the base model’s median error from 49.85 km to 1.44 km. Its accuracy approaches that of commercial APIs at the 5 km threshold and exceeds it at larger distance thresholds.
}

\begin{document}
\begingroup
  \setlength{\parskip}{0pt}
  \maketitle
  \renewcommand{\thefootnote}{\fnsymbol{footnote}}
  \footnotetext[1]{Corresponding Author}
\endgroup
\justifying
\raggedbottom

\begingroup
\setlength{\parskip}{0pt}
\noindent\begin{minipage}{\linewidth}
  \captionsetup{type=figure,skip=4pt}
  \centering
  \includegraphics[width=\linewidth]{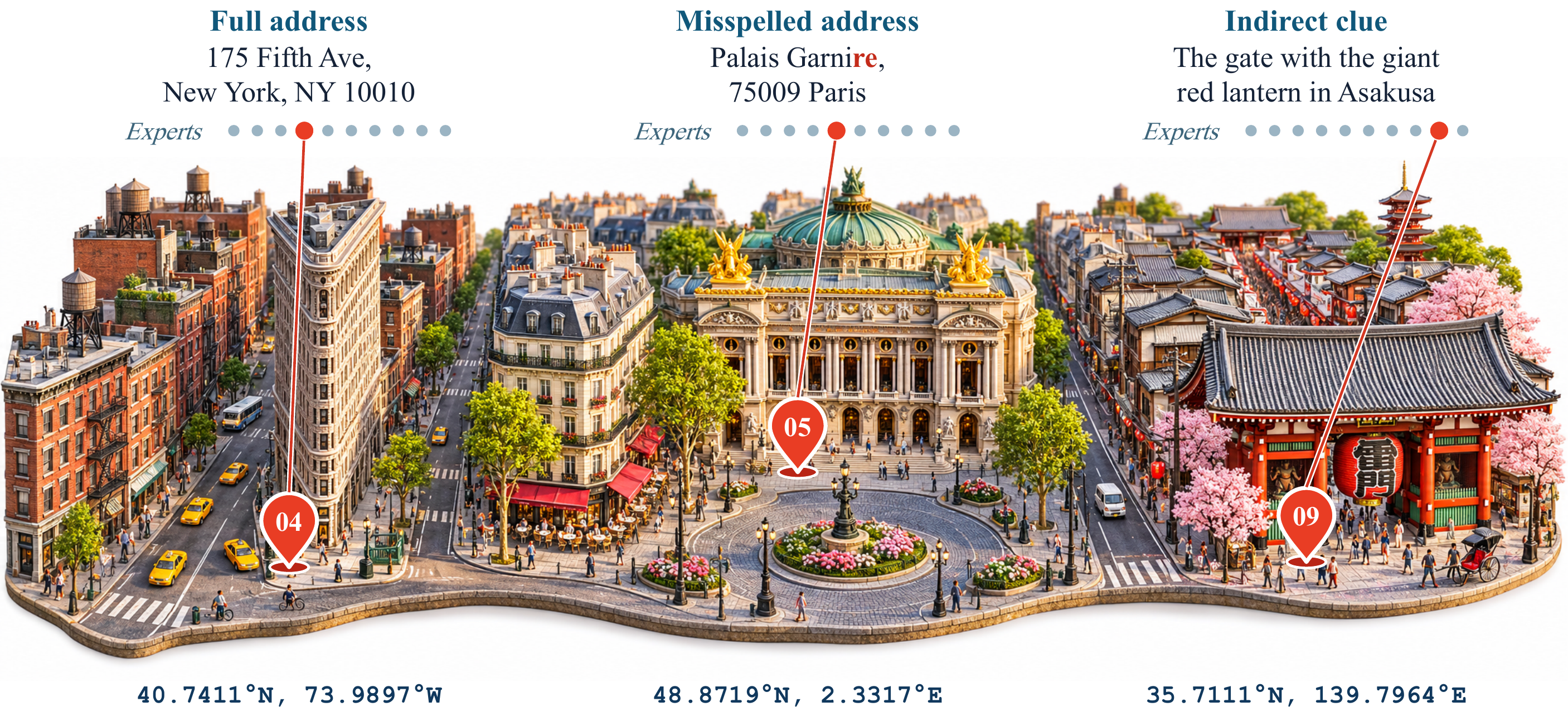}\par
  \caption{\textbf{Overview of GeoExperts.} It resolves indirect clues into addresses and selects one regional LoRA expert to predict coordinates.}
  \label{fig:geocoding}
\end{minipage}\par
\endgroup
\clearpage

\section{Introduction}\label{sec:introduction}

Geocoding~\cite{leidner2008toponym} aims to convert postal addresses, structured place names, or natural-language location descriptions into geographic coordinates~\cite{speriosu2013text,kamalloo2018coherent,wing2011simple}.
As a fundamental technology linking language to geographic space, with growing global location data and diverse user queries, geocoding systems need to combine global coverage, robustness to diverse inputs~\cite{sun2025depthac}, and efficient deployment.

Traditional geocoding systems combine address parsing with retrieval from geographic databases~\cite{speriosu2013text,kamalloo2018coherent}.
Commercial APIs~\cite{googlemaps2026,opencage,amap2026} incur costs at scale, while local systems require maintaining large address indexes.
Meanwhile, their performance depends on database coverage and input quality, making incomplete, multilingual, and implicit location descriptions challenging.
To make geocoding more robust to complex inputs, prior studies have explored statistical address parsing, fuzzy matching, and neural address normalization~\cite{cohen2003comparison,eisenstein2010latent,yassine2020leveraging,halterman2023mordecai}.
These methods typically improve individual components of traditional pipelines, while the final coordinates still depend on external candidate databases or geocoding services~\cite{cohen2003comparison,yassine2020leveraging,jin2026geoagent}.
In recent years, researchers begin to investigate whether LLMs can directly generate latitude and longitude from city names, points of interest (POIs), addresses, or complex location descriptions~\cite{li2023geolm,manvi2024geollm,cui2026reageo}.
Owing to the generalization capabilities of large language models, these approaches have shown promising performance in certain settings.

\begin{figure*}[!tp]
\centering
\includegraphics[width=\textwidth]{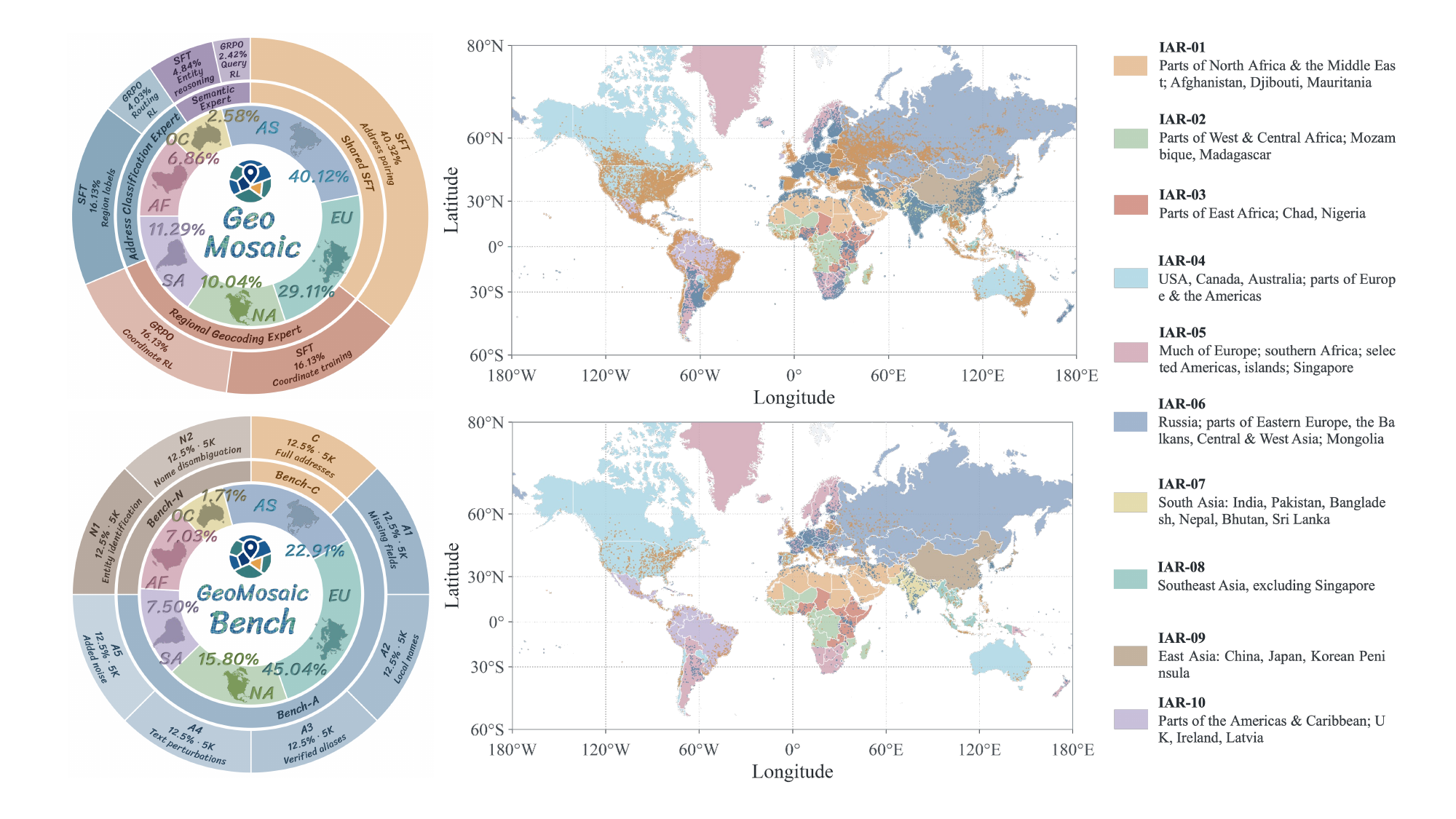}

\caption{\textbf{Data composition and geographic distribution of GeoMosaic and GeoMosaic-Bench.} The left panel shows dataset splits and sample proportions by continent. The right panel shows sample locations, with map background colors indicating the ten IARs and overlaid dots indicating individual samples.}
\label{fig:dataset}
\end{figure*}

However, existing methods still fall well behind established APIs in geocoding accuracy.
Moreover, current models are often fine-tuned on data from a single city, country, or a few regions~\cite{li2023geolm,cui2026reageo}.
This restricts their applicability and introduces a risk of catastrophic forgetting.
Existing work also typically focuses on either converting structured addresses into coordinates~\cite{cui2026reageo} or extracting addresses from natural language for external systems to resolve.
It does not provide a unified framework for standard addresses, non-standard addresses, and natural-language location descriptions.
More importantly, current publicly available address datasets typically focus on normalized addresses, or geocoding within a single region~\cite{gnaf2026,labaseadressenationale2026}.
Large-scale datasets with coordinate supervision that jointly cover multiple countries, languages, and input formats are still lacking.
Moreover, existing benchmarks rarely evaluate geocoding accuracy, the rate of valid coordinate generation, ambiguity resolution, and inference efficiency together~\cite{truong2026gpsbench,rodrigues2026geobenchllm}.

To address these challenges, we propose GeoExperts, which, to our knowledge, is the first efficient global geocoding framework that supports multiple input formats without relying on map APIs or external databases.
Learning heterogeneous address conventions and a vast, long-tailed coordinate distribution with a single lightweight model can lead to negative transfer~\cite{guo2026pvgt,sun2026gates} across regions.
We therefore adapt an expert specialization strategy~\cite{bai2026agentsa1,jin2026stateweaver} built on a shared lightweight base model.
Regional geocoding experts map structured addresses within their assigned regions to coordinates.
An address classification expert routes inputs to the appropriate regional expert, while a semantic understanding expert converts natural-language inputs into standard addresses.
Together, these experts form a complete and efficient geocoding pipeline which can handle standard addresses, non-standard addresses, and natural-language location descriptions.

We also introduce GeoMosaic, the first dataset designed for LLM-based geocoding without relying on external resources, together with a unified evaluation benchmark, GeoMosaic-Bench.
GeoMosaic covers 185 countries and regions and contains 1.24M training examples across all training stages.
The benchmark comprises standard addresses, address variants, and natural-language queries.
We report median error, hit rates at several distance thresholds, the valid prediction rate, and inference throughput.
Experimental results show that our expert specialization strategy effectively balances global geocoding accuracy, input robustness, and computational efficiency.
To sum up, our main contributions are summarized as follows:

\begin{itemize}[leftmargin=*, itemsep=2pt, topsep=1pt, parsep=0pt]

\item We propose GeoExperts, the first efficient global geocoding framework that jointly handles standard addresses, non-standard addresses, and natural-language location descriptions without relying on map APIs, gazetteers, or external databases.

\item We introduce GeoMosaic, a large-scale global dataset with coordinate supervision for standard addresses, address variants, and natural-language location queries, and GeoMosaic-Bench, a unified benchmark for evaluating geocoding across these input types and multiple performance metrics.

\item We conduct systematic comparisons and ablation studies of
    GeoExperts. The results show that GeoExperts can serve as an alternative to commercial APIs within certain accuracy requirements while handling more complex input formats.
\end{itemize}
\begin{table*}[!tp]
      \centering
      \small
      \linespread{1.0}\selectfont

      \setlength{\tabcolsep}{4pt}
      \renewcommand{\arraystretch}{1.0}
      \setlength{\extrarowheight}{0pt}
      \setlength{\aboverulesep}{0.2ex}
      \setlength{\belowrulesep}{0.3ex}

      \caption{\textbf{Overview of the GeoMosaic dataset and benchmarks.} The 1.24M training examples comprise 960K for SFT and 280K for GRPO. A geographic entity may contribute examples to multiple stages.}
      \label{tab:geomosaic_overview}

      \begin{tabular}{
          p{0.12\linewidth}
          >{\centering\arraybackslash}p{0.065\linewidth}
          >{\centering\arraybackslash}p{\dimexpr0.815\linewidth-5\tabcolsep\relax}
          @{}
      }
          \hline

          \hline

          \hline
          \multicolumn{1}{c}{\textbf{Component}}
          & \multicolumn{1}{c}{\textbf{Size}}
          & \multicolumn{1}{c@{}}{\textbf{Content}} \\
          \midrule

          Dataset
          & 1.24M
          &
          \begin{tabular}{
              @{}
              >{\centering\arraybackslash}m{0.13\linewidth}
              >{\centering\arraybackslash}m{0.075\linewidth}
              >{\centering\arraybackslash}m{\dimexpr0.795\linewidth-4\tabcolsep\relax}
              @{}
          }
              \multicolumn{1}{@{}c}{\textbf{Purpose}}
              & \multicolumn{1}{c}{\textbf{Size}}
              & \multicolumn{1}{c@{}}{\textbf{Explanation}} \\
              \cmidrule(l){1-3}

              SG SFT
              & 500K
              & Complete structured addresses paired with coordinates. \\

              RG SFT
              & 200K
              & A common entity set partitioned under
              $K=10$ for training coordinate experts. \\

              RG GRPO
              & 200K
              & Complete-address queries with reward-side frozen coordinates. \\

              AC SFT
              & 200K
              & Geocoding inputs paired with regional labels. \\

              AC GRPO
              & 50K
              & Routing queries with reward-side regional labels. \\

              SU SFT
              & 60K
              & Audited reasoning traces for entity identification
              and disambiguation. \\

              SU GRPO
              & 30K
              & Query-only rollouts optimized using GRPO. \\
          \end{tabular}
          \\
          \midrule

          Bench-C
          & 5K
          & Complete structured addresses without masking, alias
          substitution, or injected noise. \\
          \midrule

          Bench-A
          & 25K
          &
          \begin{tabular}{
              @{}
              >{\centering\arraybackslash}p{0.13\linewidth}
              >{\centering\arraybackslash}p{0.075\linewidth}
              >{\centering\arraybackslash}p{\dimexpr0.795\linewidth-4\tabcolsep\relax}
              @{}
          }
              A1 & 5K & Missing locality or street \\
              A2 & 5K & Local-language names \\
              A3 & 5K & Verified aliases \\
              A4 & 5K & Surface-form perturbations \\
              A5 & 5K & Redundant or irrelevant noise
          \end{tabular}
          \\
          \midrule

          Bench-N
          & 10K
          &
          \begin{tabular}{
              @{}
              >{\centering\arraybackslash}p{0.13\linewidth}
              >{\centering\arraybackslash}p{0.075\linewidth}
              >{\centering\arraybackslash}p{\dimexpr0.795\linewidth-4\tabcolsep\relax}
              @{}
          }
              N1 & 5K & Fact-based entity identification \\
              N2 & 5K & Intent-guided name disambiguation
          \end{tabular}
          \\
          \hline

          \hline

          \hline
      \end{tabular}
  \end{table*}

\section{Related Work}\label{sec:related}

\subsection{Geocoding Model}
Traditional commercial geocoding APIs typically retrieve candidate entities from gazetteers~\cite{speriosu2013text,gritta2018s} or classify inputs into predefined geographic regions~\cite{wing2011simple,roller2012supervised,wing2014hierarchical}.
They rely on large external databases and struggle to handle complex natural-language inputs~\cite{amap2026,baidumaps2026,opencage2026}.
To address these limitations, researchers have begun exploring end-to-end geocoding systems based on large language models.
However, existing methods typically focus on a single country or region~\cite{li2023geolm,cui2026reageo}, while those supporting global inputs still depend on calls to external services~\cite{zhang2024geogpt}.
More importantly, no existing LLM-based geocoding framework jointly supports standard addresses worldwide, robustness to address variations, and complex natural-language inputs.

\begin{figure*}[!tp]
\centering
\includegraphics[width=0.95\textwidth]{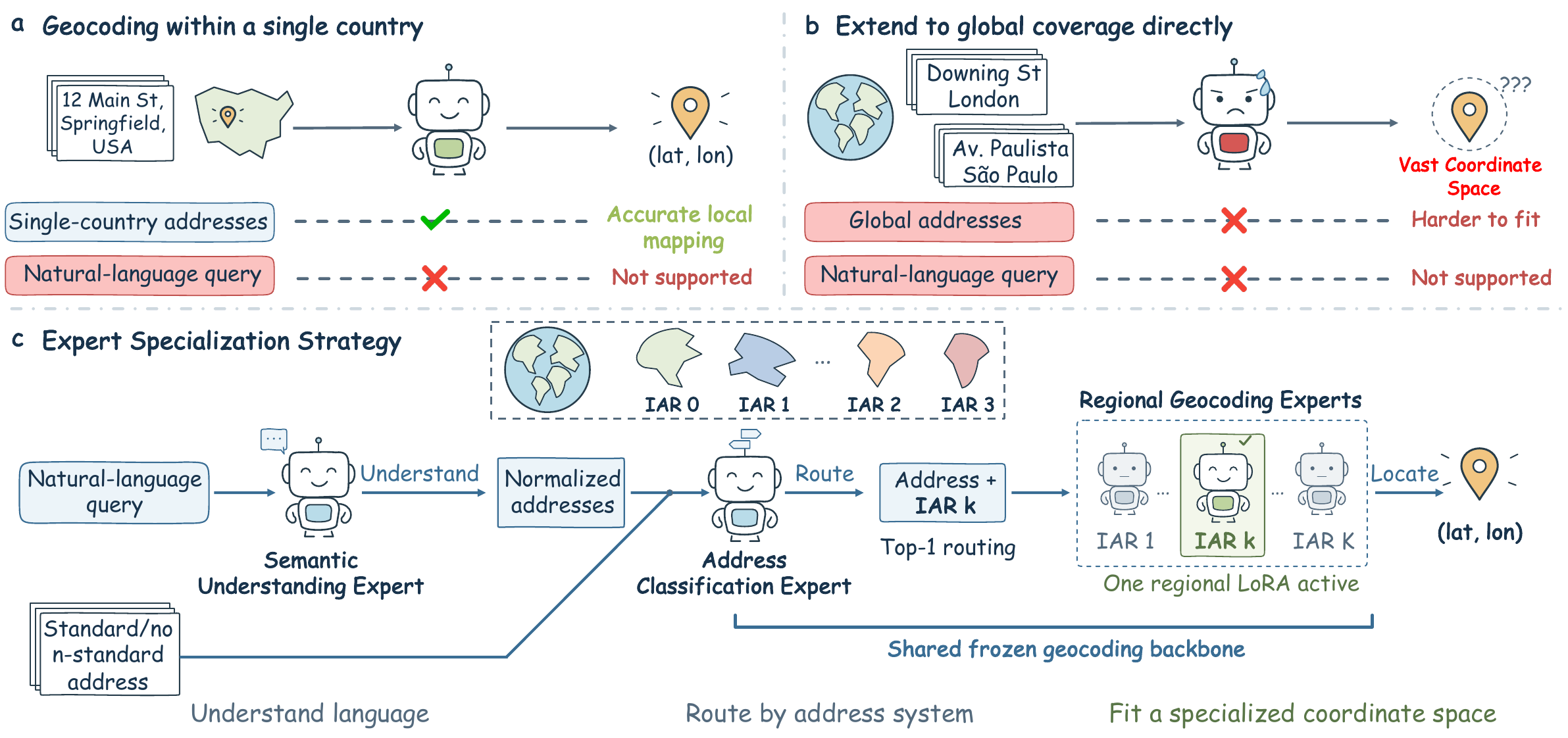}
\caption{\textbf{Pipeline of GeoExperts.} Geocoding works well within individual countries, but simply adding global data makes the expanded coordinate space difficult to model. GeoExperts uses a semantic understanding expert to normalize natural-language queries, while standard and non-standard addresses go directly to the address classification expert. Addresses are then routed to the appropriate regional geocoding expert to generate latitude and longitude.}
\label{fig:pipeline}
\end{figure*}

\subsection{Global Geocoding Datasets and Benchmarks}

Geographic databases such as OpenStreetMap~\cite{haklay2008openstreetmap}, OpenAddresses~\cite{openaddresses}, and GeoNames~\cite{geonames} provide addresses, place names, and coordinates, but have uneven coverage and lack standardized splits and evaluation protocols for model development.
Other resources focus on address parsing and normalization~\cite{usaddress2026,deepparse2026}, or toponym disambiguation and text-based geolocation~\cite{kamalloo2018coherent,lieberman2010geotagging,gritta2018s}.
More recently, ReaGeo~\cite{cui2026reageo} explores end-to-end address-to-coordinate generation mainly in Beijing and Singapore, while MESSY STREETS~\cite{gaere2026messystreets} evaluates non-standard addresses from European and American web pages.
However, neither provides global coverage of standard addresses, non-standard addresses, and natural-language location queries, leaving a need for unified datasets and benchmarks for retrieval-free geocoding across diverse address systems and input formats.

\section{A new Geocoding Dataset and Benchmark: GeoMosaic}

We construct GeoMosaic, a dataset for LLM-based geocoding without map APIs or external geographic retrieval at inference time, together with GeoMosaic-Bench, a unified evaluation benchmark.
\Cref{fig:dataset} summarizes the data composition and geographic distribution of GeoMosaic and GeoMosaic-Bench.
We first collect approximately 6.13 million candidate records from OpenStreetMap~\cite{openstreetmap2026}, restricting targets to named points and compact areas such as shops, buildings, and facilities. Each record is re-extracted from a frozen source PBF (Protocolbuffer Binary Format) and checked for required geometric validity, duplicate entity identity, and benchmark leakage. Further cleaning and country-level water-filling sampling improve geographic balance, yielding a pool of 2 million distinct entities across 185 countries and regions, each with a complete structured address and corresponding coordinates. Detailed eligibility thresholds and quality-control procedures are provided in \cref{sec:dataset_construction,sec:benchmark_construction}.
A complete structured address lists the country, optional administrative areas, locality, optional sublocality, street, and named target, ordered from coarse to fine.
\Cref{sec:structured_address} defines completeness and specifies how we serialize these fields.
At inference time, GeoExperts also accepts partial and noisy addresses.

\subsection{GeoMosaic Dataset}
As shown in \cref{tab:geomosaic_overview}, GeoMosaic provides training data for the shared backbone and three expert types.
From the 2M candidate pool balanced through country-level water-filling sampling, we select 500K address-coordinate pairs in proportion to each country or region's share for backbone training.
For regional geocoding and address classification, we define Institutional Address Regimes (IARs) based on writing systems, administrative hierarchies, and regional balance.
We use capacity-constrained water-filling sampling across IARs to obtain 400K examples for regional geocoding and 250K for address classification.
The combined number of training examples per IAR ranges from 52,455 to 69,887, depending on data availability.
For the semantic expert, we construct 90K query-structured address pairs using geographic facts from Wikidata~\cite{wikidata2026}.
We use 30K pairs for GRPO. For SFT, GPT-5.6~Sol~\cite{openai2026gpt56} generates reasoning traces for the other 60K pairs.

\subsection{GeoMosaic Bench}

GeoMosaic-Bench consists of three complementary evaluation components, Bench-C, Bench-A, and Bench-N, which assess standard address geocoding, robustness to non-standard addresses, and natural-language location understanding, respectively.
This design distinguishes basic geocoding accuracy from robustness to address variations and semantic understanding, helping identify the sources of model errors and the capabilities that require further improvement.
Bench-C is sampled from the 2 million candidate records through a sampling process separate from training-set construction and contains structured addresses with complete fields and standard formatting.
Bench-A evaluates missing fields, multilingual names, aliases, character perturbations, and redundant information. A1, A4, and A5 are paired transformations of Bench-C, while A2 and A3 use independently verified name variants.
Both Bench-C and its derived Bench-A variants undergo explicit non-overlap checks against the training set to ensure train-test separation.
Bench-N follows the same construction process as the training data for the semantic understanding expert.
It selects geographic entities from the candidate pool and uses related geographic facts from Wikidata to construct natural-language location queries.
This component includes N1 and N2, which evaluate the model's ability to infer locations from factual clues and user needs.
Detailed definitions and input formats for each subtask are provided in \cref{tab:geomosaic_overview}.

\begin{figure*}[!tp]
\centering
\includegraphics[width=0.95\textwidth]{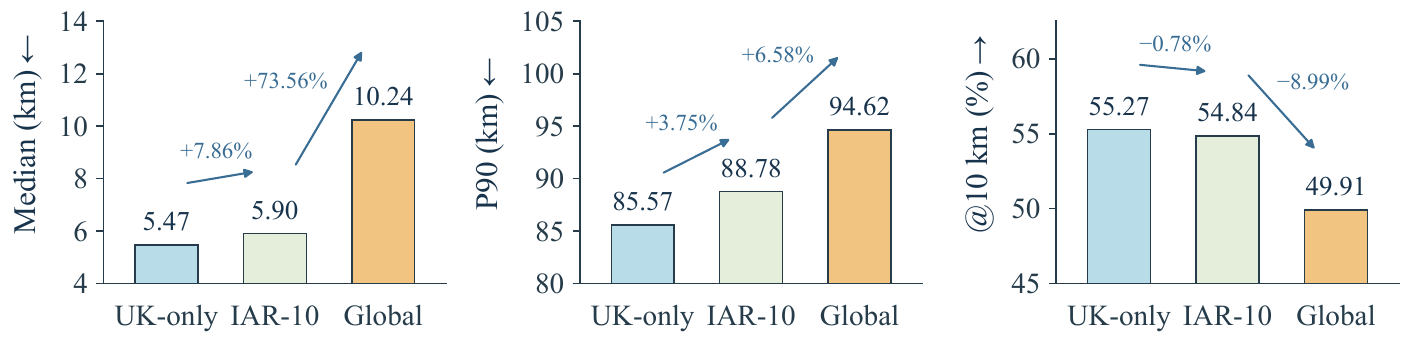}
\caption{\textbf{The need for expert specialization.}  \textbf{UK-Only}: Trained only on UK data. \textbf{IAR-10}: Regional experts trained separately for each of the ten IARs. \textbf{Global}: Trained jointly on global data. }
\label{fig:find}
\end{figure*}

\section{Methodology}
\Cref{fig:pipeline} illustrates the overall GeoExperts pipeline, including semantic understanding, address classification, and regional coordinate generation.
GeoExperts consists of three types of experts with complementary roles: Regional Geocoding Experts, an Address Classification Expert, and a Semantic Understanding Expert.
For standard and non-standard addresses, the address classification expert first identifies the appropriate region based on its address system.
The corresponding regional geocoding expert is then activated to map the original address directly to latitude and longitude.
For natural-language inputs, the semantic understanding expert first interprets location clues and generates a normalized, structured address.
This address then follows the same classification and regional geocoding process.

\subsection{Expert Specialization Strategy}

Prior studies~\cite{cui2026reageo} have shown that regional fine-tuning can give lightweight language models strong geocoding capabilities.
However, with limited model capacity, jointly learning heterogeneous address conventions worldwide and large-scale address-coordinate mappings may reduce regional geocoding accuracy.
As shown in \cref{fig:find}, the model trained only on UK data (UK-only) performs well within the UK.
At a fixed budget of 3,707 examples, uniform global sampling yields worse UK accuracy than UK-only training.
By comparison, the expert for the IAR containing the UK is trained on 20,121 examples from that partition and retains UK accuracy close to country-specific training while covering a broader region. A separate global model trained on all 200k examples achieves comparable UK performance.

To balance regional specialization with global coverage, two researchers grouped countries and regions into ten IARs by comparing major languages, writing systems, administrative hierarchies, and address-naming conventions. \Cref{sec:iar_details} provides the criteria and regime characteristics.
Within the limited sample space of each IAR, we use LoRA~\cite{hu2021lora} to train a regional geocoding expert specialized in that regime.
We also train an address classification expert to identify the IAR of each input address and route the request to the corresponding regional expert for geocoding.
Only one regional LoRA adapter is activated for each input, so the number of active parameters does not grow linearly with the number of experts.
Furthermore, when new address data become available for a region, only the corresponding LoRA adapter needs to be updated, without retraining the entire global model.
We then introduce a semantic understanding expert to convert natural-language queries into structured addresses that the downstream address classification and regional geocoding modules can process.

\begin{figure*}[!tp]
\centering
\includegraphics[width=1\textwidth]{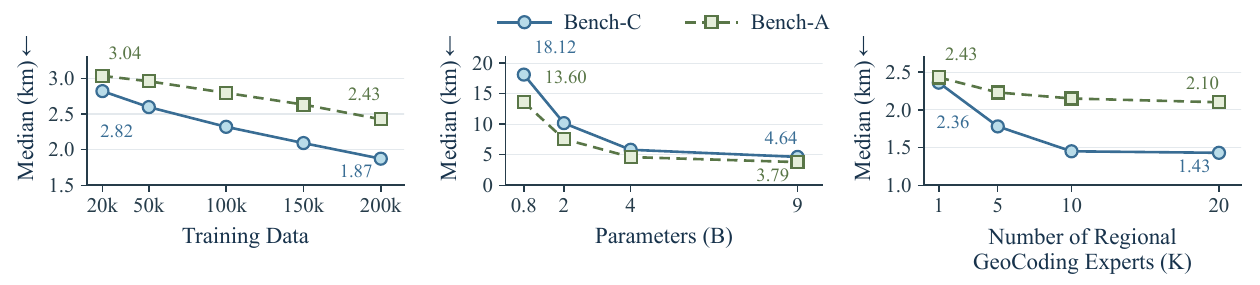}
\caption{\textbf{Scaling analysis.} From left to right, the panels show how the number of training
  samples, model parameter count, and number of regional experts
  ($K$) affect median location error on Bench-C and Bench-A.
  Lower values are better.}
\label{fig:scaling}
\end{figure*}

\subsection{Regional Geocoding Experts}

In GeoExperts, each regional geocoding expert learns the conditional mapping from address representations within a specific IAR to latitude and longitude in decimal degrees.
Let $\mathcal{D}_k=\{(a_i,y_i)\}$ denote the training data for the $k$-th IAR, where $a_i$ is an input address and $y_i=(\phi_i,\lambda_i)$ represents the reference coordinates. The regional expert models
\begin{equation}
     p_k(y\mid a)=
     p\bigl(y\mid a;\theta_{\mathrm{g}},\Delta\theta_k\bigr),
\end{equation}
where $\theta_{\mathrm{g}}$ denotes the frozen parameters of the global geocoding backbone, and $\Delta\theta_k$ refers to the trainable parameters of the $k$-th regional LoRA adapter.
Regional LoRA experts share a global backbone to retain transferable knowledge while specializing in narrower address distributions, reducing training and storage costs relative to separate full models and enabling efficient regional updates.

\subsection{Address Classification Expert}

We train a separate address classification expert to select a regional adapter by predicting the IAR ID from the geographic cues in the input address.
When fields are missing, the expert can still use the remaining place names, language, and address structure to infer the region.
This expert shares the same frozen global geocoding backbone with the regional geocoding experts but uses its own classification LoRA parameters $\Delta\theta_{\mathrm{cls}}$.
Given an address $\tilde a$, the classification expert estimates
\begin{equation}
p_{\mathrm{cls}}(z\mid \tilde a)
=p\bigl(z\mid \tilde a;\theta_{\mathrm{g}},\Delta\theta_{\mathrm{cls}}\bigr),
\qquad z\in\{1,\ldots,K\}.
\end{equation}
It then selects the IAR through a top-1 decision:
\begin{equation}
\hat z
=
\arg\max_z p_{\mathrm{cls}}(z\mid\tilde a).
\end{equation}
During inference, the system first loads the classification LoRA adapter onto the shared backbone to predict the IAR.
It then unloads this adapter and dynamically loads $\Delta\theta_{\hat z}$ for a second inference pass that maps the address to coordinates.
Since only low-rank adapters are switched rather than full model weights, this two-stage process maintains low storage and model-switching overhead.

\subsection{Semantic Understanding Expert}

To extend GeoExperts from address inputs to natural-language location descriptions, we introduce a semantic understanding expert.
Natural-language inputs may contain redundant text, indirect references, or location clues that require contextual interpretation~\cite{wang2026game408}.
The address classification expert therefore cannot reliably assign
such inputs directly to an IAR.
To avoid interference between open-ended semantic reasoning and fine-grained coordinate fitting under a limited parameter budget, we use a language model separate from the geocoding backbone and adapt it with a
semantic understanding LoRA adapter.
Given a natural-language query $q_{\mathrm{NL}}$,
this expert generates
\begin{equation}
\mathcal{E}_{\mathrm{sem}}(q_{\mathrm{NL}})
=
(r,a),
\end{equation}
where $r$ is an explicit reasoning trace~\cite{yin2026discprm} used to resolve location clues, and $a$ is the resulting structured address. The trace is supervised during semantic SFT and generated before the address at inference time to organize factual clues and intent constraints and make the interpretation inspectable. Examples appear in \cref{fig:case_study_2}.
The address classification expert uses $a$ to select a regional geocoding expert, which then predicts the coordinates from $a$. Neither expert receives the reasoning trace $r$.
\begin{equation}
\hat z = \arg\max_z p_{\mathrm{cls}}(z\mid a),\qquad (\hat\phi,\hat\lambda) = \mathcal{E}_{\mathrm{geo}}^{(\hat z)}(a).
\end{equation}
This cascade separates natural-language interpretation and address-to-coordinate mapping into two clearly defined sub-tasks and forms a unified geocoding framework for standard addresses, non-standard addresses, and natural-language inputs.

\subsection{Training of Experts}

\myPara{Supervised expert adaptation.} We first perform full-parameter supervised fine-tuning of the base model on address--coordinate pairs from around the world to establish basic global geocoding capabilities.
The resulting model serves as the shared backbone for the regional geocoding experts and the address classification expert.
We then freeze this backbone and train separate LoRA adapters for these experts.
Each regional geocoding expert uses address--coordinate pairs from its corresponding IAR to learn fine-grained geocoding mappings within that partition.
The address classification expert takes addresses as input and uses the corresponding IAR IDs as supervision labels, learning to route requests to the appropriate regional expert.
Natural-language semantic reasoning and precise coordinate fitting have different objectives.
To reduce interference from geocoding adaptation with semantic understanding, the semantic understanding expert uses the original base model as a separate backbone and undergoes supervised fine-tuning with LoRA.
Given a natural-language query, it generates a reasoning process that resolves location clues, along with the structured address.

\myPara{Reinforcement Learning with GRPO.} To align the reinforcement learning objective with final geocoding accuracy, we design a multiscale distance reward based on the Haversine distance between predicted and ground-truth coordinates.
Let $d$ denote the location error in kilometers.
We define the reward as
\begin{equation}
R_{\mathrm{dist}}(d)
= \sum_{j=1}^{3} w_j \exp\!\left(-\frac{d}{\tau_j}\right)
+ w_{\mathrm{g}}\operatorname{clip}\!\left(
1-\frac{\log(1+d)}{\log(1+D)},\,0,\,1
\right),
\label{eq:distanc}
\end{equation}
where $\tau_j$ controls the distance scale of each exponential term, and $D$ is a global distance normalization constant.
The operator $\operatorname{clip}(\cdot,0,1)$ clips values to $[0,1]$.
All weights are nonnegative and satisfy $\sum_{j=1}^{3}w_j+w_{\mathrm{g}}=1$.
The exponential terms provide feedback on location errors at different spatial scales, while the logarithmic term preserves distinguishable reward signals even for large errors.
We then use GRPO~\cite{guo2025deepseek,yang2025humanomniv2} to further optimize each expert's LoRA adapter, starting from its SFT checkpoint.
For each input, the model generates multiple candidate outputs and updates its parameters based on relative rewards within the group, while keeping the backbone frozen.
The regional geocoding experts optimize coordinate predictions on address samples from their respective IARs using both distance and format rewards.
The address classification expert combines an exact-match reward for the IAR ID with a format reward to improve partition selection accuracy.
Once the regional and classification experts are trained, we apply GRPO to the semantic understanding expert, using the frozen downstream geocoding pipeline to compute rewards.
We combine the distance reward in \cref{eq:distanc} with two auxiliary terms for output format and type (\cref{sec:auxiliary_rewards}).
During this stage, the classification expert, regional experts, and all backbone parameters remain frozen, and only the semantic expert's LoRA adapter is updated.

\section{Experiments}\label{sec:experiments}

\subsection{Experimental Details}

 \textbf{Implementation details.} All components of GeoExperts are fine-tuned from the Qwen3.5-4B base model on $8\times$ NVIDIA A40 GPUs.  The evaluation is mainly on $2\times$ NVIDIA GeForce RTX 3090 GPUs.
The SFT and GRPO hyperparameters for the shared backbone and individual experts, including learning rates, batch sizes, LoRA configurations, training budgets, and reward-related settings, are provided in \cref{tab:geocoding_hyperparameters}.

\myPara{Evaluation Metrics.}\label{sec:evaluation_metrics}
We use the Haversine distance between the predicted coordinate and the frozen reference coordinate as the primary geocoding error.
Given two points with latitudes and longitudes $(\phi_1,\lambda_1)$ and $(\phi_2,\lambda_2)$, respectively, we first compute
\begin{equation}
a = \sin^{2}\left(\frac{\phi_2-\phi_1}{2}\right)
+ \cos(\phi_1)\cos(\phi_2)
\sin^{2}\left(\frac{\lambda_2-\lambda_1}{2}\right),
\end{equation}
followed by
\begin{equation}
d =
2R\operatorname{atan2}\left(\sqrt{a},\sqrt{1-a}\right),
\end{equation}
where all angular values are converted to radians and the Earth radius is fixed to $R=6371.0\,\mathrm{km}$.
Point targets use their OSM node coordinates as reference locations, whereas compact-area targets use deterministic interior representative points.
We pool all queries evaluated across the specified benchmarks and report the percentage yielding valid coordinates (Valid).
The hit rate (@$\tau$) is the percentage of all queries with a valid prediction satisfying $d\leq\tau$ for $\tau\in\{1,5,25\}$\,km.

Unless otherwise noted, missing and invalid predictions count as misses.
For each system, we compute distance statistics separately for each benchmark and each subtask.
We assign missing or invalid predictions the largest valid error in the corresponding group and use linear interpolation to compute the median (Med.) and 90th percentile (P90) in kilometers.
If a group has no valid predictions, both percentiles are undefined.
Higher rates and lower errors are better.

\subsection{Main Results}

\begin{table*}[!tp]
    \centering
    \small
    \renewcommand{\arraystretch}{1.06}
    \caption{\textbf{Overall geocoding results.} Within each group, the best result is in \textbf{bold} and the second best is \underline{underlined}. GeoNorm is unranked. For GeoExperts and the commercial APIs, Valid is computed over the queries evaluated on Bench-C and Bench-A. For GPT-4.1, it includes all 40,000 queries from Bench-C, Bench-A, and Bench-N. See \cref{sec:evaluation_metrics} for metric definitions and the treatment of invalid predictions.}
    \label{tab:main_overall_metrics}
    \textls[-22]{\begin{geotabular}{17}{lcccccccccccccccc}
        \hline

        \hline

        \hline
        \multirow{2}{*}{\textbf{Model}}
        & \multirow{2}{*}{\makecell{\textbf{Valid}\\\textbf{(\%)}}}
        & \multicolumn{5}{c}{\textbf{Bench-C}}
        & \multicolumn{5}{c}{\textbf{Bench-A}}
        & \multicolumn{5}{c}{\textbf{Bench-N }} \\
        \cmidrule(lr){3-7}\cmidrule(lr){8-12}\cmidrule(lr){13-17}
        & & \textbf{Med.}$\downarrow$ & \textbf{P90}$\downarrow$
        & \textbf{@1}$\uparrow$ & \textbf{@5}$\uparrow$ & \textbf{@25}$\uparrow$
        & \textbf{Med.}$\downarrow$ & \textbf{P90}$\downarrow$
        & \textbf{@1}$\uparrow$ & \textbf{@5}$\uparrow$ & \textbf{@25}$\uparrow$
        & \textbf{Med.}$\downarrow$ & \textbf{P90}$\downarrow$
        & \textbf{@1}$\uparrow$ & \textbf{@5}$\uparrow$ & \textbf{@25}$\uparrow$ \\
        \midrule
        \multicolumn{17}{l}{\textit{Commercial Geocoding APIs}} \\
        OpenCage
        & \underline{68.16} & \textbf{0.00} & \underline{19266.35} & \textbf{74.84}
        & \textbf{75.42} & \underline{75.76}
        & \textbf{0.04} & \underline{19799.17} & \textbf{54.03} & \underline{54.77} & \underline{55.19}
        & -- & -- & -- & -- & -- \\
        Geoapify
        & \textbf{90.17} & \underline{0.01} & \textbf{5223.52} & \underline{67.00} & \underline{72.80} & \textbf{76.40}
        & \underline{0.61} & \textbf{18532.14} & \underline{52.56} & \textbf{59.52} & \textbf{65.20}
        & -- & -- & -- & -- & -- \\
        \midrule
        \multicolumn{17}{l}{\textit{Local Gazetteer Retrieval}} \\
        GeoNorm
        & 48.80
        & 336.81 & 1530.24
        & 3.24 & 6.25 & 11.28
        & 264.89 & 1474.69
        & 9.88 & 13.23 & 18.14
        & -- & -- & -- & -- & -- \\
        \hline
        \multicolumn{17}{l}{\textit{Closed-source models or large open-source models}} \\
        GPT-4.1
        & 97.25 & \textbf{2.20} & \underline{28.44} & \textbf{27.80} & \textbf{71.24} & \underline{89.30}
        & \textbf{1.54} & 46.34 & \textbf{39.00} & \underline{74.46} & 87.92
        & \textbf{471.61} & 9153.47 & \textbf{7.17} & \textbf{17.08} & \textbf{23.74} \\
        DeepSeek-V4-Flash
        & \textbf{99.99} & \underline{2.29} & \textbf{25.59} & \underline{27.20} & \underline{69.66} & \textbf{89.88}
        & \underline{1.58} & \textbf{24.31} & \underline{38.78} & \textbf{75.09} & \textbf{90.11}
        & \underline{519.63} & \underline{8783.10} & \underline{5.10} & 14.12 & \underline{20.58} \\
        Doubao-Seed-2.0-Lite
        & \underline{99.90} & 2.76 & 33.22 & 20.98 & 65.34 & 88.12
        & 1.90 & \underline{33.03} & 32.41 & 71.98 & \underline{88.74}
        & 527.12 & \textbf{8745.63} & 5.05 & \underline{14.23} & 20.03 \\
        \midrule
        \multicolumn{17}{l}{\textit{Open-source general models}} \\
        Qwen3-4B
        & \textbf{100.00} & 132.92 & 740.44 & 0.48 & 4.34 & 20.16
        & 76.32 & 616.20 & 2.35 & 12.50 & 32.72
        & 1144.65 & \textbf{9751.59} & 0.71 & 3.89 & 8.51 \\
        Qwen3.5-4B
        & \textbf{100.00} & 49.85 & 386.45 & 2.96 & 17.48 & 40.56
        & 21.56 & 322.46 & 9.59 & 29.88 & 51.91
        & 2044.35 & 10586.54 & \underline{1.51} & 6.30 & 11.39 \\
        InternLM3-8B
        & \underline{99.99} & 83.06 & 598.14 & 0.62 & 5.38 & 25.40
        & 46.06 & 446.68 & 4.03 & 16.36 & 39.34
        & 1131.09 & \underline{10078.63} & 0.88 & 5.09 & 10.21 \\
        Gemma3-4B
        & \underline{99.99} & 132.30 & 773.88 & 0.40 & 3.82 & 18.36
        & 76.82 & 615.05 & 2.25 & 11.47 & 28.87
        & 1245.92 & 10128.02 & 0.49 & 3.46 & 7.95 \\
        Gemma3-12B
        & \underline{99.99} & 43.43 & 341.46 & 1.38 & 11.26 & 36.94
        & 27.58 & 326.66 & 4.78 & 20.54 & 47.98
        & 885.60 & 10158.17 & 1.36 & 6.20 & 12.88 \\
        Llama3.2-3B
        & \textbf{100.00} & 70.91 & 554.04 & 0.70 & 7.54 & 30.26
        & 40.09 & 470.40 & 4.21 & 18.38 & 42.39
        & 1137.79 & 10289.88 & 0.70 & 3.50 & 8.20 \\
        MiniCPM5-2B
        & \textbf{100.00} & 339.31 & 3289.34 & 0.32 & 1.14 & 6.04
        & 223.53 & 3350.05 & 1.72 & 5.44 & 14.45
        & 4128.62 & 10483.16 & 0.26 & 1.41 & 3.43 \\
        \hdashline

        \hdashline
        \rowcolor[HTML]{fff5f4}
        GeoExperts-SFT (Ours)
        & 99.54 & \underline{1.69} & \underline{104.09} & \underline{39.58} & \underline{68.72} & \underline{82.36}
        & \underline{2.50} & \underline{150.63} & \underline{31.68} & \underline{62.55} & \underline{77.86}
        & \underline{841.82} & 10575.36 & \textbf{2.27} & \textbf{9.24} & \underline{14.61} \\
        \rowcolor[HTML]{fff5f4}
        \textbf{GeoExperts (Ours)}
        & \textbf{100.00} & \textbf{1.44} & \textbf{92.35} & \textbf{43.16} & \textbf{70.50} & \textbf{83.40}
        & \textbf{2.19} & \textbf{140.00} & \textbf{34.54} & \textbf{64.50}
        & \textbf{78.92}
        & \textbf{806.25} & 10236.20 & \textbf{2.27} & \underline{9.22} & \textbf{14.79} \\
        \hline

        \hline

        \hline
    \end{geotabular}}
\end{table*}

\textbf{Performance on GeoMosaic-Bench.} As shown in \cref{tab:main_overall_metrics}, GeoExperts substantially improves geocoding for both standard and non-standard addresses.
Relative to Qwen3.5-4B, it reduces median error on Bench-C ($49.85 \rightarrow 1.44$ km) and Bench-A ($21.56 \rightarrow 2.19$ km), while maintaining a 100\% valid output rate on both tasks.
On the natural-language task Bench-N, GeoExperts reduces the base model's median error from 2044.35 km to 806.25 km.
Although commercial APIs retain an advantage in median error, GeoExperts achieves accuracies of 83.40\% and 78.92\% at the 25 km threshold on Bench-C and Bench-A, respectively, exceeding all compared commercial APIs.
We additionally evaluate a local GeoNorm gazetteer baseline ~\cite{zhang-bethard-2023-improving} with visible-country filtering on Bench-C/A.
For GeoNorm, Med., P90, and hit rates use valid outputs to separate returned-candidate accuracy from retrieval coverage, since queries without retrieved candidates will return random results far from the ground truth, affecting the analysis of the experiment results. Valid (\%) still uses all queries.
Together, these results show that GeoExperts supports diverse input formats within a unified framework and offers a viable alternative to commercial APIs in applications with greater tolerance for location errors.

\textbf{Scaling Analysis.} As shown in \cref{fig:scaling}, GeoExperts improves both standard address geocoding and robustness to non-standard inputs as training data and model capacity increase.
Increasing training samples from 20K to 200K reduces median error on Bench-C ($2.82 \rightarrow 1.87$ km) and Bench-A ($3.04 \rightarrow 2.43$ km).
Scaling from 0.8B to 9B parameters further demonstrates consistent benefits across the two tasks, with median error reductions of 74.4\% and 72.1\%, respectively.
Expert specialization also improves accuracy, reducing median errors by 38.6\% and 11.5\% as $K$ increases from 1 to 10, while keeping only one regional LoRA adapter active per request.
Increasing $K$ to 20 yields only another 0.02 km and 0.05 km improvement on the two tasks, respectively, while requiring more adapters to train, store, and manage. Moreover,~\cref{fig:scaling} shows that increasing \(K\) from 10 to 20 yields only marginal performance gains. We therefore choose $K=10$ as a trade-off between geocoding accuracy and system complexity.

\begin{table*}[!tp]
    \centering
    \small
    \renewcommand{\arraystretch}{1.09}
    \caption{\textbf{Component ablation.} SU, SG, AC, and RG denote Semantic Understanding Expert, Shared Geocoding Backbone, Address Classification Expert, and Regional Geocoding Experts, respectively. “/” indicates that the expert is not required for the task.}
    \label{tab:component_ablation}
    \begin{geotabular}{14}{lccccccccccccc}
        \hline

        \hline

        \hline
        \multirow{2}{*}{\textbf{Model}}
        & \multicolumn{4}{c}{\textbf{Components}}
        & \multicolumn{3}{c}{\textbf{Bench-C}}
        & \multicolumn{3}{c}{\textbf{Bench-A}}
        & \multicolumn{3}{c}{\textbf{Bench-N}} \\
        \cmidrule(lr){2-5}
        \cmidrule(lr){6-8}
        \cmidrule(lr){9-11}
        \cmidrule(lr){12-14}
        & \textbf{SU}
        & \textbf{SG}
        & \textbf{AC}
        & \textbf{RG}
        & \textbf{Med.} $\downarrow$
        & \textbf{P90} $\downarrow$
        & \textbf{@5} $\uparrow$
        & \textbf{Med.} $\downarrow$
        & \textbf{P90} $\downarrow$
        & \textbf{@5} $\uparrow$
        & \textbf{Med.} $\downarrow$
        & \textbf{P90} $\downarrow$
        & \textbf{@5} $\uparrow$ \\
        \midrule


        \multicolumn{5}{l}{Using Qwen3.5-4B for all experts}
        & 48.39 & 386.45 & 17.56
        & 21.78 & 325.87 & 29.94
        & 1029.73 & 12682.22 & 8.65 \\
        \midrule

        Using SG for all experts
        & / & \cmark & &
        & 3.42 & 224.56 & 57.12
        & 3.92 & 245.14 & 54.36
        & -- & -- & -- \\

        Using Qwen3.5-4B for RG
        & / & \cmark & \cmark &
        & 51.11 & 390.77 & 16.70
        & 23.90 & 335.15 & 28.60
        & -- & -- & -- \\

        Using Qwen3.5-4B for AC
        & / & \cmark & & \cmark
        & \underline{1.46} & \underline{95.44} & \underline{70.28}
        & \underline{2.21} & \textbf{138.94} & \underline{64.48}
        & -- & -- & -- \\
        \hdashline

        \hdashline
        \rowcolor[HTML]{fff5f4}
        \textbf{GeoExperts + Qwen3.5-4B for SU}
        & / & \cmark & \cmark & \cmark
        & \textbf{1.44} & \textbf{92.35} & \textbf{70.50}
        & \textbf{2.19} & \underline{140.00} & \textbf{64.50}
        & -- & -- & -- \\
        \midrule

        Using Qwen3.5-4B for other experts
        & \cmark & & &
        & -- & -- & --
        & -- & -- & --
        & 820.32 & 10283.38 & 9.13 \\

        Using SG for other experts
        & \cmark & \cmark & &
        & -- & -- & --
        & -- & -- & --
        & 818.13 & 10277.62 & 8.78 \\

        Using Qwen3.5-4B for RG
        & \cmark & \cmark & \cmark &
        & -- & -- & --
        & -- & -- & --
        & 816.83 & 10253.32 & 8.95 \\

        Using Qwen3.5-4B for AC
        & \cmark & \cmark & & \cmark
        & -- & -- & --
        & -- & -- & --
        & \underline{816.54} & \textbf{10217.11} & \underline{9.15} \\
        \hdashline

        \hdashline
        \rowcolor[HTML]{fff5f4}
        \textbf{GeoExperts (Ours)}
        & \cmark & \cmark & \cmark & \cmark
        & -- & -- & --
        & -- & -- & --
        & \textbf{806.25} & \underline{10236.20} & \textbf{9.22} \\
        \hline

        \hline

        \hline
    \end{geotabular}
\end{table*}

\begin{table*}[!tp]
      \centering
      \renewcommand{\arraystretch}{1.0}
      \small
      \caption{\textbf{Ablation study on AC and RG.} Best and second-best results are in \textbf{bold} and \underline{underlined}}
      \label{tab:coordinate_training_stage_ablation}
      \begin{geotabular}{15}{ccccccccccccccc}
          \hline

          \hline

          \hline
          \multicolumn{5}{c}{\textbf{Training stage}}
          & \multicolumn{5}{c}{\textbf{Bench-C}}
          & \multicolumn{5}{c}{\textbf{Bench-A}} \\
          \cmidrule(lr){1-5}
          \cmidrule(lr){6-10}
          \cmidrule(lr){11-15}
          \multirow{2}{*}{\textbf{SG}}
          & \multicolumn{2}{c}{\textbf{AC}}
          & \multicolumn{2}{c}{\textbf{RG}}
          & \multirow{2}{*}{\textbf{Med.}$\downarrow$}
          & \multirow{2}{*}{\textbf{P90}$\downarrow$}
          & \multirow{2}{*}{\textbf{@1}$\uparrow$}
          & \multirow{2}{*}{\textbf{@5}$\uparrow$}
          & \multirow{2}{*}{\textbf{@25}$\uparrow$}
          & \multirow{2}{*}{\textbf{Med.}$\downarrow$}
          & \multirow{2}{*}{\textbf{P90}$\downarrow$}
          & \multirow{2}{*}{\textbf{@1}$\uparrow$}
          & \multirow{2}{*}{\textbf{@5}$\uparrow$}
          & \multirow{2}{*}{\textbf{@25}$\uparrow$} \\
          \cmidrule(lr){2-3}
          \cmidrule(lr){4-5}
          & \textbf{SFT} & \textbf{GRPO}
          & \textbf{SFT} & \textbf{GRPO}
          & & & & & & & & & & \\
          \midrule

          \multicolumn{5}{c}{Qwen3.5-4B}
          & 49.85 & 386.45 & 2.96 & 17.48 & 40.56
          & 21.56 & 322.46 & 9.59 & 29.88 & 51.91 \\
          \midrule

          \cmark &  & & &
          & 3.38 & 225.04 & 26.64 & 57.16 & 74.20
          & 3.92 & 246.91 & 22.98 & 54.34 & 71.89 \\

          \cmark & \cmark & & \cmark &
          & 1.69 & 104.09
          & 39.58 & 68.72 & 82.36
          & 2.50 & 150.63
          & 31.68 & 62.55 & 77.86 \\

          \cmark & \cmark & \cmark & \cmark &
          & 1.52 & 94.37 & 42.66 & 70.18 & \textbf{83.52}
          & 2.24 & 140.99 & 34.18 & 64.26 & 78.83 \\

          \cmark & \cmark & & \cmark & \cmark
          & \underline{1.45} & \textbf{92.29}
          & \underline{43.10} & \textbf{70.70} & \underline{83.44}
          & \textbf{2.17} & \textbf{138.86}
          & \textbf{34.69} & \textbf{64.73} & \textbf{79.02} \\
          \hdashline

          \hdashline
          \rowcolor[HTML]{fff5f4}
          \cmark & \cmark & \cmark & \cmark & \cmark
          & \textbf{1.44} & \underline{92.35} & \textbf{43.16} & \underline{70.50} & 83.40
          & \underline{2.19} & \underline{140.00} & \underline{34.54} & \underline{64.50} & \underline{78.92} \\
          \hline

          \hline

          \hline
      \end{geotabular}
  \end{table*}

\textbf{Replacing Commercial APIs in Real-World Tasks.} As shown in \cref{tab:noisy_address_applications}, GeoExperts maintains a 100\% valid output rate across all settings and achieves median errors of 3.13 km and 2.35 km on noisy CRM and OCR inputs, respectively.
Compared with direct OpenCage calls, it substantially improves accuracy at the 5 km threshold on noisy CRM ($2.0\% \rightarrow 60.0\%$) and OCR ($5.8\% \rightarrow 64.0\%$) inputs.

\textbf{OCR and CRM Geocoding.} \Cref{tab:noisy_address_applications} compares GeoExperts and OpenCage on clean and noisy versions of CRM records and OCR documents.
Each pair shares the same reference coordinates. We describe how we construct the paired inputs in \cref{sec:application_data}.
The results suggest that GeoExperts can serve as an alternative to direct API calls for noisy inputs when kilometer-level errors are acceptable.

\subsection{Ablation Analysis}

\begin{table*}[tp]

      \centering
      \small
      \renewcommand{\arraystretch}{1.0}
      \setlength{\GeoTableGap}{12pt}

      \setlength{\GeoLeftWidth}{0.45\linewidth}
      \setlength{\GeoRightWidth}{\linewidth-\GeoLeftWidth-\GeoTableGap}

      \sbox{\GeoLeftCaption}{%
          \begin{minipage}[t]{\GeoLeftWidth}
              \caption{\textbf{Ablation study on SU.} }
              \label{tab:reasoning_training_stage_ablation}
          \end{minipage}%
      }

      \sbox{\GeoRightCaption}{%
          \begin{minipage}[t]{\GeoRightWidth}
              \caption{\textbf{Applications in tasks requiring geocoding.}}
              \label{tab:noisy_address_applications}
          \end{minipage}%
      }

      \setlength{\GeoCaptionHeight}{%
          \ht\GeoLeftCaption+\dp\GeoLeftCaption
      }
      \ifdim
          \dimexpr\ht\GeoRightCaption+\dp\GeoRightCaption\relax
          >\GeoCaptionHeight
          \setlength{\GeoCaptionHeight}{%
              \ht\GeoRightCaption+\dp\GeoRightCaption
          }
      \fi

      \begin{minipage}[t]{\GeoLeftWidth}
          \centering
          \parbox[t][\GeoCaptionHeight][t]{\linewidth}{%
              \usebox{\GeoLeftCaption}%
          }\par
          \nointerlineskip
          \renewcommand{\arraystretch}{1.26}%
              \begin{geotabular}{8}{cccccccc}
                  \hline

                  \hline

                  \hline
                  \multicolumn{4}{c}{\textbf{Training stage}}
                  & \multicolumn{2}{c}{\textbf{N1}}
                  & \multicolumn{2}{c}{\textbf{N2}} \\
                  \cmidrule(lr){1-4}
                  \cmidrule(lr){5-6}
                  \cmidrule(lr){7-8}
                  \multicolumn{3}{c}{\textbf{SFT}}
                  & \multirow{2}{*}{\textbf{GRPO}}
                  & \multirow{2}{*}{\textbf{Med.}$\downarrow$}
                  & \multirow{2}{*}{\textbf{@25}$\uparrow$}
                  & \multirow{2}{*}{\textbf{Med.}$\downarrow$}
                  & \multirow{2}{*}{\textbf{@25}$\uparrow$} \\
                  \cmidrule(lr){1-3}
                  \textbf{Base} & \textbf{SG} & \textbf{AC}
                  & & & & & \\
                  \midrule

                  \multicolumn{4}{l}{Qwen3.5-4B $\rightarrow$ SG}
                  & 8662.86 & 1.62
                  & 7996.78 & 1.64 \\
                  \midrule

                  \cmark & & &
                  & \underline{710.41} & \underline{21.50}
                  & \underline{943.31} & \underline{7.72} \\

                  & \cmark & &
                  & 1158.58 & 8.00
                  & 2103.17 & 2.80 \\

                  & & \cmark &
                  & 1836.28 & 1.20
                  & 5704.69 & 0.20 \\
                  \hdashline

                  \hdashline
                  \rowcolor[HTML]{fff5f4}
                  \cmark & & & \cmark
                  & \textbf{668.77} & \textbf{21.74}
                  & \textbf{906.80} & \textbf{7.84} \\
                  \hline

                  \hline

                  \hline
              \end{geotabular}%
      \end{minipage}%
      \hfill
      \begin{minipage}[t]{\GeoRightWidth}
          \centering
          \parbox[t][\GeoCaptionHeight][t]{\linewidth}{%
              \usebox{\GeoRightCaption}%
          }\par
          \nointerlineskip
          \renewcommand{\arraystretch}{1.02}%
          \begin{geotabular}{7}{lcccccc}
              \hline

              \hline

              \hline
              \textbf{Scenario}
              & \textbf{Input}
              & \textbf{System}
              & \textbf{Valid}
              & \makecell{\textbf{Med.}\\\textbf{km}$\downarrow$}
              & \makecell{\textbf{@5}\\\textbf{km}$\uparrow$}
              & \makecell{\textbf{@25}\\\textbf{km}$\uparrow$} \\
              \midrule

              \multirow{4}{*}{CRM/CSV}
              & Clean & OpenCage
              & 85.2\%
              & \textbf{0.000}
              & \textbf{79.0}
              & \textbf{79.2} \\

              & Clean & Ours
              & \textbf{100.0\%}
              & 2.428
              & 68.0
              & 78.0 \\
              \cmidrule(lr){2-7}

              & Noisy & OpenCage
              & 18.0\%
              & 6325.461
              & 2.0
              & 2.0 \\

              & Noisy & Ours
              & \textbf{100.0\%}
              & \textbf{3.127}
              & \textbf{60.0}
              & \textbf{72.0} \\
              \midrule

              \multirow{4}{*}{\makecell[l]{OCR\\document}}
              & Clean & OpenCage
              & 38.0\%
              & 6059.804
              & 5.8
              & 9.4 \\

              & Clean & Ours
              & \textbf{100.0\%}
              & \textbf{2.561}
              & \textbf{64.0}
              & \textbf{76.0} \\
              \cmidrule(lr){2-7}

              & Noisy & OpenCage
              & 37.8\%
              & 6115.880
              & 5.8
              & 9.4 \\

              & Noisy & Ours
              & \textbf{100.0\%}
              & \textbf{2.346}
              & \textbf{64.0}
              & \textbf{74.0} \\
              \hline

              \hline

              \hline
          \end{geotabular}%
      \end{minipage}
  \end{table*}

  \begin{table*}[!t]
    \centering
    \small
    \renewcommand{\arraystretch}{1.1}

    \caption{{\textbf{Manual versus data-driven $K=10$ partitioning on Bench-C and Bench-A.}}}
    \label{tab:manual_data_driven_k10}
    \begin{geotabular}{12}{lccccccccccc}
        \hline

        \hline

        \hline
        \multirow{2}{*}{\textbf{Partition}}
        & \multirow{2}{*}{\makecell{\textbf{Valid}\\\textbf{(\%)}}}
        & \multicolumn{5}{c}{\textbf{Bench-C}}
        & \multicolumn{5}{c}{\textbf{Bench-A}} \\
        \cmidrule(lr){3-7}\cmidrule(lr){8-12}
        & & \textbf{Med.}$\downarrow$ & \textbf{P90}$\downarrow$
        & \textbf{@1}$\uparrow$ & \textbf{@5}$\uparrow$ & \textbf{@25}$\uparrow$
        & \textbf{Med.}$\downarrow$ & \textbf{P90}$\downarrow$
        & \textbf{@1}$\uparrow$ & \textbf{@5}$\uparrow$ & \textbf{@25}$\uparrow$ \\
        \hline
        Data-driven
        & 99.52
        & 1.56 & 97.19 & 40.56 & 69.92 & 83.20
        & 2.32 & 146.11 & 32.82 & 63.64 & 78.30 \\
        \rowcolor[HTML]{fff5f4}
        \hdashline
        \textbf{Manual (Ours)}
        & \textbf{100.00}
        & \textbf{1.44} & \textbf{92.35} & \textbf{43.16} & \textbf{70.50} & \textbf{83.40}
        & \textbf{2.19} & \textbf{140.00} & \textbf{34.54} & \textbf{64.50} & \textbf{78.92} \\
        \hline

        \hline

        \hline
    \end{geotabular}
\end{table*}

\textbf{Effectiveness of Components.} In \cref{tab:component_ablation}, adding regional and classification experts to the shared backbone reduces median error from 3.42 to 1.44 km on Bench-C and from 3.92 to 2.19 km on Bench-A. The classifier also improves @5 accuracy. On Bench-N, the semantic expert drives the main reduction in median error (1029.73 to 820.32 km), which falls to 806.25 km with the downstream experts. The full model achieves the lowest median error and highest @5 accuracy.

\textbf{Ablation on Training Strategies.} \Cref{tab:coordinate_training_stage_ablation} shows progressive gains from shared-backbone training and expert SFT, with further accuracy gains from GRPO. GRPO reduces median error more when applied to the regional experts than to the classifier, which already achieves over 95\% accuracy after SFT. Applying GRPO to both yields no consistent additional gains. For the semantic expert, GRPO improves median error and @25 accuracy on both N1 and N2 as shown in \cref{tab:reasoning_training_stage_ablation}.

\textbf{Effect of Partitioning Strategy.} At $K=10$, \cref{tab:manual_data_driven_k10} compares the manually defined IARs with data-driven partitioning. On both Bench-C and Bench-A, the manual IARs yield lower median and P90 errors and higher hit rates at every reported distance threshold. We describe the data-driven partitioning method in~\cref{sec:data_driven}.

\begin{samepage}
\textbf{Discussion of Decoupling.} As shown in \cref{tab:reasoning_training_stage_ablation}, we initialize the semantic understanding expert from the original base model, the shared geocoding backbone (SG), or the address classification expert (AC).
After semantic SFT, initialization from the original base model performs best on both N1 and N2, reducing N2 median error relative to initialization from SG ($2103.17 \rightarrow 943.31$ km) or AC ($5704.69 \rightarrow 943.31$ km).
This suggests that adaptation for coordinate prediction and regional classification may interfere with subsequent semantic learning.
We therefore train the semantic expert independently from the original base model and connect it to downstream experts through structured addresses, decoupling semantic reasoning from geocoding adaptation.

\end{samepage}

\section{Conclusions}\label{sec:conclusion}

We introduce GeoExperts, which combines regional expert specialization on a shared backbone with an independent semantic understanding module.
It jointly handles standard addresses, non-standard addresses, and natural-language location descriptions without external geographic resources at inference time.
We also construct GeoMosaic and GeoMosaic-Bench to provide training resources and unified evaluation for global geocoding.
Experiments demonstrate the value of expert specialization for geocoding accuracy and complex input handling.
They also show that GeoExperts has the potential to replace commercial APIs in noisy business scenarios where kilometer-level location errors are acceptable, offering a viable approach to locally deployable global geocoding.

\section{Acknowledgment.}
This work was partially funded by the National Key Research and Development Project of China (No. 2024YFE0100700), NSFC (No. 62495061, 62522607, 62276145), Shenzhen Science and Technology Program (BE2024JSJ12005), and the Fundamental Research Funds for the Central Universities (Nankai University) under Grant 070-63253220.

\appendix

\section*{Appendix}

\section{More Experiments}

\subsection{Task-level Comparison}

As shown in \cref{tab:main_task_medians}, GeoExperts also outperforms the original base model when handling missing fields, multilingual expressions, and alias substitution, although performance varies across tasks.
The median errors on A2 and A3 are 1.20 km and 2.71 km, respectively, compared with 10.75 km on A1.
This indicates that missing key address fields remains a major challenge.

\subsection{Training with other model families}
To assess the applicability of our training method across model families, we train nine base models from five families for geocoding.
All experiments use $K=10$, 100K training samples, and ground-truth IAR routing.
As shown in \cref{tab:base_model_family}, all models improve consistently on Bench-C and Bench-A.
Median and 90th-percentile (P90) errors decrease, while accuracy improves at all distance thresholds, showing that the method works across different architectures and model sizes.
For example, the median errors of Gemma3-4B-IT and Llama3.2-3B-Instruct on Bench-C decrease from 132.30 km and 70.91 km to 15.43 km and 10.92 km, respectively, representing reductions of 88.3\% and 84.6\%.
After training, Qwen3.5-9B performs best in this comparison, with median errors of 5.88 km on Bench-C and 4.40 km on Bench-A.
This indicates that base model capabilities still affect final geocoding accuracy.
These results validate the effectiveness of geocoding adaptation across model families, but primarily reflect regional expert capabilities because ground-truth IAR routing is used.
\subsection{Comparison of geocoding across IARs}
To analyze regional expert specialization, we construct a diagnostic set of 1,000 samples, with 100 samples per IAR, and evaluate each regional expert across all partitions.
\cref{tab:iar10_transfer_matrix} reports the mean $\log(1+d_{\mathrm{Hav}})$, with rows indicating the deployed expert and columns indicating the samples' ground-truth IAR.
Lower values are better.
The corresponding regional expert achieves the lowest error in nine of the ten partitions.
Matching expert--IAR pairs have a mean score of 1.7471, compared with 2.1163 for mismatched pairs, indicating that regional adaptation develops geocoding capabilities suited to the target partition.
This advantage is particularly clear for IAR-02 and IAR-03, where the corresponding experts score 2.2461 and 1.5914, compared with the best scores of 3.5707 and 2.7123 among other experts, respectively.
Overall, these results support IAR-based regional geocoding and show that accurate routing helps realize the benefits of regional expert adaptation.

\subsection{Analysis of inference efficiency}
\cref{tab:inference_efficiency} presents the end-to-end inference throughput of OpenCage and GeoExperts, together with additional efficiency metrics for GeoExperts.
Both systems process 30,000 queries.
OpenCage achieves an observed throughput of 11.67 samples/s, whereas GeoExperts achieves 8.81 samples/s, corresponding to approximately 75.5\% of the observed OpenCage throughput.
GeoExperts runs in BF16 precision on four NVIDIA A40 GPUs and sequentially invokes the Address Classification Expert and a Regional Geocoding Expert, resulting in two serial model requests per sample.
Under this multi-stage inference pipeline, the system processes 17.62 model requests/s and achieves prompt-prefill and output-generation throughputs of 10,064.57 tok./s and 281.18 tok./s, respectively.
The substantially lower generation throughput indicates that autoregressive decoding remains the primary performance bottleneck.
Loading the model weights requires 5.36 GiB per GPU, excluding the memory occupied by the KV cache and CUDA graphs.
The four A40 GPUs provide a theoretical peak BF16 throughput of 598.80 TFLOP/s.
Overall, despite performing two-stage inference for routing and regional coordinate prediction, GeoExperts achieves an aggregate throughput close to that of the external geocoding API, demonstrating the practical batch-serving efficiency of the proposed expert-based architecture.

\section{Detailed Information About GeoMosaic}

\subsection{Data Source}

We obtain global OpenStreetMap data from Geofabrik and store them in Protocolbuffer Binary Format (PBF)~\cite{geofabrik2026}.
We then use Osmium to locally filter nodes, ways, and relations with name tags, covering administrative areas, settlements, natural geographic features, landmarks, points of interest, and transportation facilities.
For each candidate object, we use its OSM object type and numeric identifier to locate it in the corresponding source PBF file, then re-extract and verify its geometry.
For point entities, we use the original node coordinates directly.
For polygon entities, we deterministically compute a representative point inside the polygon and use it as the coordinate annotation.
Source region labels and candidate bounding-box centers are retained only as auxiliary metadata and are not used to determine coordinate annotations.

\subsection{Dataset Construction}\label{sec:dataset_construction}

\myPara{Structured Address Representation.}\label{sec:structured_address}
For an entity $e$, we represent its address as follows:
\begingroup
\begin{equation}
\mathcal A(e)=(c,\mathbf a,\ell,s,r,f),\qquad
\mathbf a=(a_1,\ldots,a_m).
\label{eq:structured_address_schema}
\end{equation}
\endgroup
A complete record requires a country $c$, a locality $\ell$ (city, town, or village), a street $r$, and a named target $f$. We include the optional administrative chain $\mathbf a$ (outermost first) and sublocality $s$ only when supported by consistent source values.
\begingroup
\begin{equation}
\operatorname{Complete}(\mathcal A)=\mathbf 1\bigl[
\operatorname{valid}(c)\land\operatorname{valid}(\ell)
\land\operatorname{valid}(r)\land\operatorname{valid}(f)
\land\bigl(\mathbf a=\varnothing\lor
\bigwedge_{a_i\in\mathbf a}\operatorname{valid}(a_i)\bigr)
\land\bigl(s=\varnothing\lor\operatorname{valid}(s)\bigr)\bigr].
\label{eq:structured_address_completeness}
\end{equation}
\endgroup
The predicate $\operatorname{valid}$ accepts cleaned, nonempty text of at most 255 characters, excluding placeholders and disallowed control characters. We serialize $c,a_1,\ldots,a_m,\ell,s,r,f$ in order, skipping absent optional fields and separating values with a comma and a space, as in ``United States, California, San Francisco, The Embarcadero, Ferry Building.''

We check $\operatorname{Complete}(\mathcal A)$ when constructing canonical records. Task inputs may omit or alter fields.
AC and RG can process partial addresses at inference, as in Bench-A task A1, which omits either the locality or the street.

\myPara{Water-Filling Sampling}
To mitigate the substantial geographic imbalance in raw OpenStreetMap coverage, we adopt deterministic, capacity-constrained water-filling sampling.
The sampler first covers every country with eligible candidates and then progressively raises the sampling level of all countries that retain sufficient supply.
Once a country exhausts its eligible candidates, its allocation is fixed, while the remaining quota continues to be distributed among countries with available supply.
Within each country, candidates are selected in rotation across localities, target categories, and geometry types, with a fixed random seed and versioned ranking keys ensuring reproducibility.
This strategy reduces the dominance of data-rich regions and improves global geographic coverage without duplicating samples, synthesizing entities, or relaxing quality and leakage constraints.

\myPara{Deduplication}
We apply two-stage quality control to GeoMosaic and GeoMosaic-Bench: first screening candidates for address and geometry eligibility, then checking their consistency, uniqueness, and separation from frozen evaluation data.

\textbf{Stage 1: Data Screening.} We re-extract each candidate from the original PBF using its OSM object type and numeric ID and verify its address fields and geometry. For an eligible named point or compact area, we verify the country, locality, street, and named feature against the source. We reject the candidate if any required field is missing or inconsistent. We retain optional administrative areas and sublocalities only when the source confirms them without ambiguity.

Geometry validation then checks that object and geometry types agree: a Point must originate from a node, and a Polygon or MultiPolygon from a way or relation. All coordinates must be finite, with longitude in $[-180,180]$ and latitude in $[-90,90]$. Each polygon ring must be closed and contain at least four positions and three distinct vertices. We reject unparseable geometries, polygons with ambiguous spherical orientation, and area targets without a deterministic interior representative point. For each area target, let $A$ denote spherical area, $P$ perimeter, $p$ the interior representative point, and $V_{\mathrm{outer}}$ the set of outer-ring vertices. The following three conditions must hold simultaneously:
\begingroup
\begin{equation}
  A\leq 250{,}000\,\mathrm{m}^{2},\qquad
  \frac{4\pi A}{P^{2}}\geq 0.15,\qquad
  \max_{v\in V_{\mathrm{outer}}}d_{\mathrm{Hav}}(p,v)\leq 250\,\mathrm{m}.
  \label{eq:compact_area_screening}
\end{equation}
\endgroup
The first two constraints limit the target’s area and its degree of elongation or dispersion. The third requires every outer-ring vertex to lie within 250 m of the coordinate label. Accepted point targets retain their native node coordinates, while accepted area targets use deterministic interior representative points as coordinate labels. Candidates that violate these constraints, cross geographic boundaries, or lack a stable representative location are therefore removed before deduplication.

\textbf{Stage 2: Data Rechecking.} For records that pass Stage 1, we replay extraction and geometry computation to confirm that the address fields, geometry, and coordinate labels agree with the frozen source. We then perform deduplication at both entity and address levels. Entity-level deduplication uses the raw-PBF-reverified combination of OSM object type and numeric ID to prevent repeated targets in the coordinate master. Coordinates and POI names are not primary keys because distinct objects may share these values, while a single object may have multiple names or aliases.

Address-level rechecking normalizes each model-visible address and tests whether it maps to multiple distinct eligible targets. For example, node 123 and way 456 may both serialize as \lq\lq United States, Springfield, Main Street, Central Library.\rq\rq\ If such an exact collision occurs, we exclude all associated candidates rather than selecting one. Collisions are determined before final leakage filtering and sampling so that another rule's removal of one target cannot create spurious uniqueness. Before training samples are drawn, we then exclude every frozen benchmark target and its declared leakage closure, including associated members, name variants, geometries, and target points. From the resulting eligible pool, we derive the SG, RG, AC, and SU SFT views and the corresponding RG, AC, and SU GRPO views using task-specific filters, fixed seeds, stable rankings, and, where appropriate, water-filling over countries, IARs, or feature types.

To complement programmatic rechecking, two reviewers inspect a sample of the resulting datasets. First, they verify address fields, target identities, and factual clues against OSM and Wikidata evidence. Second, they compare canonical addresses with their paired variants to check whether field deletion, character perturbations, and added information follow the task rules, preserve the target, and introduce any conflicting places. Finally, for N1/N2, they assess query sufficiency and ambiguity before viewing the reference answer, then verify the target against source evidence and search the declared candidate domain for alternative entities satisfying the same conditions. The reviewers independently record decisions and issue types and cross-check samples on which they disagree.

The two reviewers independently examined the same sample of 1,000 examples, with an initial agreement rate of 99.5\%. Following source-based rechecking of disagreements, two examples were confirmed to contain errors, representing 0.2\% of the audited sample.

\begin{table*}[!tp]
      \centering
      \small
      \setlength{\abovecaptionskip}{2pt}
      \renewcommand{\arraystretch}{1.1}
      \caption{\textbf{Task-level geocoding results.} We report median Haversine error in kilometers for each task. C1 is the sole task in Bench-C. Within each group, the best result is in \textbf{bold} and the second best is \underline{underlined}. Dashes indicate unevaluated tasks.}
      \label{tab:main_task_medians}
      \begin{geotabular}{9}{lcccccccc}
          \hline

          \hline

          \hline
          \multirow{2}{*}{\textbf{Model}}
          & \multicolumn{1}{c}{\textbf{Bench-C}}
          & \multicolumn{5}{c}{\textbf{Bench-A}}
          & \multicolumn{2}{c}{\textbf{Bench-N}} \\
          \cmidrule(lr){2-2}
          \cmidrule(lr){3-7}
          \cmidrule(lr){8-9}
          & \textbf{C1}
          & \textbf{A1} & \textbf{A2} & \textbf{A3}
          & \textbf{A4} & \textbf{A5}
          & \textbf{N1} & \textbf{N2} \\
          \midrule

          \multicolumn{9}{l}{\textit{Commercial Geocoding APIs}} \\

          OpenCage
          & \textbf{0.00} & \textbf{0.00}
          & \textbf{0.01} & \textbf{0.01} & \underline{5589.69} & \underline{5772.44}
          & -- & -- \\

          Geoapify
          & \underline{0.01} & \underline{0.01} & \underline{0.02} & \underline{0.02} & \textbf{64.23} & \textbf{69.65}
          & -- & -- \\

          \midrule

          \multicolumn{9}{l}{\textit{Closed-source models or large open-source models}} \\

          GPT-4.1
          & \textbf{2.20} & \textbf{3.85} & \textbf{0.48} & \textbf{0.83} & \textbf{2.13} & \textbf{2.10}
          & 461.87 & \textbf{475.29} \\

          DeepSeek-V4-Flash
          & \underline{2.29} & \underline{4.83} & \underline{0.50} & \underline{0.90} & \underline{2.31} & \underline{2.30}
          & \underline{453.60} & \underline{575.02} \\

          Doubao-Seed-2.0-Lite
          & 2.76 & 5.33 & 0.76 & 1.14 & 2.78 & 2.67
          & \textbf{448.46} & 590.30 \\
          \midrule

          \multicolumn{9}{l}{\textit{Open-source general models}} \\

          Qwen3.5-4B
          & 49.85 & 73.63 & 3.13 & 7.49 & 49.87 & 47.66
          & 1579.79 & 2627.44 \\

          InternLM3-8B
          & 83.06 & 110.35 & 8.29 & 18.15 & 83.83 & 80.32
          & 1009.84 & 1239.78 \\

          Gemma3-12B
          & 43.43 & 65.76 & 6.66 & 13.85 & 43.23 & 42.44
          & 807.97 & 951.17 \\

          \hdashline

          \hdashline
          \rowcolor[HTML]{fff5f4}
          GeoExperts-SFT (Ours)
          & \underline{1.69}
          & \underline{12.45}
          & \underline{1.38}
          & \underline{3.01}
          & \underline{1.67}
          & \underline{2.11}
          & \underline{710.41}
          & \underline{943.31} \\

          \rowcolor[HTML]{fff5f4}
          \textbf{GeoExperts (Ours)}
          & \textbf{1.44}
          & \textbf{10.75}
          & \textbf{1.20}
          & \textbf{2.71}
          & \textbf{1.44}
          & \textbf{1.85}
          & \textbf{668.77}
          & \textbf{906.80} \\
          \hline

          \hline

          \hline
      \end{geotabular}
  \end{table*}

\myPara{Data Reuse}
GeoMosaic permits controlled entity reuse both within individual datasets and across training objectives.
Within-dataset reuse occurs primarily in the SU data, where multiple queries and reasoning templates are intentionally derived from the same geographic entity to improve robustness to different clue formulations~\cite{sun2026swim}.
Across tasks, the same location may supervise address-to-coordinate prediction in SG or RG SFT, IAR assignment in AC SFT, coordinate or routing optimization in RG or AC GRPO, and clue composition or name disambiguation in SU SFT and SU GRPO.
SG SFT remains entity-disjoint from the principal regional-coordinate and routing-RL datasets, whereas audited overlap is retained among RG SFT, AC SFT, RG GRPO, and AC GRPO when the same entity provides complementary supervision.
AC SFT and AC GRPO remain mutually disjoint, while SU SFT and SU GRPO intentionally share a subset of entities to support a progression from supervised reasoning to reinforcement optimization~\cite{sail2026scientific}.
Such reuse does not amount to training repeatedly on identical examples, because the stages differ in their model-visible inputs, supervision targets, reward functions, and optimized components.
To prevent evaluation leakage while reusing verified data across training tasks, we exclude all frozen benchmark entities and their leakage closures at every stage of construction.

\begin{table*}[!tp]
    \centering
    \small
    \renewcommand{\arraystretch}{1.1}
    \caption{\textbf{Base-model-family comparison before and after geocoding
    training on Bench-C and Bench-A.} Base denotes the original model
    checkpoint. Trained denotes the matched $K=10$, 100k-training-row,
    assigned-oracle setting. We compute the median and P90 errors over all coordinate
    predictions and use all samples to compute hit rates.}
    \label{tab:base_model_family}
    \begin{geotabular}{12}{llrrrrrrrrrr}
        \toprule
        & & \multicolumn{5}{c}{\textbf{Bench-C}} & \multicolumn{5}{c}{\textbf{Bench-A}} \\
        \cmidrule(lr){3-7}\cmidrule(lr){8-12}
        \textbf{Model} & \textbf{Stage} & \textbf{Med.}$\downarrow$ & \textbf{P90}$\downarrow$ &
        \textbf{@1}$\uparrow$ & \textbf{@5}$\uparrow$ & \textbf{@25}$\uparrow$ &
        \textbf{Med.}$\downarrow$ & \textbf{P90}$\downarrow$ &
        \textbf{@1}$\uparrow$ & \textbf{@5}$\uparrow$ & \textbf{@25}$\uparrow$ \\
        \midrule
        \multirow{2}{*}{MiniCPM5-1B}
        & Base & 7230.096 & 14429.597 & 0.10 & 0.16 & 0.38
        & 7645.404 & 14436.849 & 0.088 & 0.332 & 0.828 \\
        & Trained & 114.405 & 827.681 & 1.12 & 7.02 & 25.10
        & 99.215 & 705.020 & 1.112 & 8.208 & 25.208 \\
        \addlinespace[1pt]
        \multirow{2}{*}{MiniCPM5-2B}
        & Base & 339.311 & 3289.338 & 0.32 & 1.14 & 6.04
        & 223.534 & 3350.049 & 1.724 & 5.436 & 14.448 \\
        & Trained & 46.920 & 560.503 & 2.92 & 16.66 & 41.08
        & 29.512 & 405.878 & 5.020 & 23.520 & 47.956 \\
        \addlinespace[1pt]
        \multirow{2}{*}{Qwen3.5-0.8B}
        & Base & 358.762 & 1784.561 & 0.38 & 2.76 & 9.56 & 223.306 & 1390.713 & 2.768 & 9.964 & 18.884 \\
        & Trained & 35.050 & 561.350 & 4.92 & 25.16 & 46.66 & 21.621 & 426.558 & 7.760 & 31.664 & 51.436 \\
        \addlinespace[1pt]
        \multirow{2}{*}{Qwen3.5-2B}
        & Base & 156.571 & 814.946 & 0.92 & 6.64 & 19.60 & 89.242 & 645.009 & 5.028 & 17.276 & 32.336 \\
        & Trained & 17.024 & 373.206 & 7.62 & 31.72 & 53.86 & 10.338 & 310.736 & 10.984 & 38.796 & 59.104 \\
        \addlinespace[1pt]
        \multirow{2}{*}{Qwen3.5-4B}
        & Base & 49.854 & 386.453 & 2.96 & 17.48 & 40.56
        & 21.562 & 322.462 & 9.588 & 29.880 & 51.912 \\
        & Trained & 7.979 & 215.679 & 11.52 & 41.78 & 64.76
        & 5.659 & 207.684 & 16.576 & 47.680 & 68.172 \\
        \addlinespace[1pt]
        \multirow{2}{*}{Qwen3.5-9B}
        & Base & 24.936 & 319.269 & 5.34 & 24.92 & 50.10 & 11.268 & 253.731 & 12.624 & 37.272 & 59.948 \\
        & Trained & 5.880 & 138.605 & 13.60 & 46.52 & 71.14 & 4.403 & 129.893 & 19.652 & 52.612 & 73.756 \\
        \addlinespace[1pt]
        \multirow{2}{*}{InternLM3-8B}
        & Base & 83.058 & 598.136 & 0.62 & 5.38 & 25.40 & 46.059 & 446.678 & 4.032 & 16.356 & 39.336 \\
        & Trained & 26.421 & 283.773 & 2.26 & 17.36 & 48.88 & 16.532 & 248.971 & 5.576 & 27.152 & 56.984 \\
        \addlinespace[1pt]
        \multirow{2}{*}{Gemma3-4B-IT}
        & Base & 132.300 & 773.885 & 0.40 & 3.82 & 18.36
        & 76.822 & 615.052 & 2.252 & 11.468 & 28.868 \\
        & Trained & 15.429 & 212.736 & 4.38 & 28.48 & 59.04
        & 11.203 & 187.743 & 6.536 & 33.844 & 63.532 \\
        \addlinespace[1pt]
        \multirow{2}{*}{Llama3.2-3B-Instruct}
        & Base & 70.907 & 554.037 & 0.70 & 7.54 & 30.26 & 40.086 & 470.398 & 4.212 & 18.384 & 42.388 \\
        & Trained & 10.924 & 178.429 & 5.52 & 31.68 & 64.94 & 7.886 & 166.427 & 8.788 & 39.528 & 68.992 \\
        \bottomrule
    \end{geotabular}
\end{table*}

\subsection{Benchmark Construction}\label{sec:benchmark_construction}

GeoMosaic-Bench uses candidates that pass raw OSM PBF re-extraction, address-completeness validation, geometry verification, and visible-input collision resolution.
Before task generation, we apply stratified, capacity-constrained water-filling sampling over countries, IARs, and feature types to prevent a small number of data-rich countries or frequent facility categories from dominating the evaluation.
The formal benchmark comprises three parts.
Bench-C contains 5,000 direct-geocoding examples, each requiring a model to predict coordinates from a verified complete structured address containing the country, administrative areas, locality, street, and named feature.
Bench-A contains five robustness tasks, A1--A5, with 5,000 examples per task.
A1, A4, and A5 transform the same Bench-C addresses while preserving the target entities, geometries, and coordinate labels. Each transformed query must uniquely identify its target in both the typed structured address and its plain-text serialization.
Specifically, A1 removes either the locality or street while retaining the country, remaining administrative fields, and named feature. A4 deterministically composes at least two surface perturbations, including adjacent-character transposition, source-supported abbreviation, punctuation replacement, casing changes, duplicated whitespace, and Unicode decomposition.
A5 appends auxiliary form fields without changing the paired Bench-C address components or coordinate label. Of these examples, 2,500 repeat the already visible country, locality, and complete formatted address. The other 2,500 use the same target-independent template: \textit{recipient=NXQ-731}, \textit{phone=000-000-0000}, \textit{department=ZX-831}, \textit{floor=NQ-204}, \textit{room=XM-508}, and \textit{delivery\_note=ZR-115}. The fixed template controls the added content reproducibly.
The builder allows redundant fields only when they exactly repeat consistent visible country, locality, or formatted-address values. Irrelevant fields must come from the frozen target-independent allowlist. Checks cover permitted field keys, normalized values, consistency with the original address, and forbidden answer-bearing content such as coordinates, entity IDs, and target hints. Noise is rejected if a value equals or contains a complete place-name phrase from the frozen collision index.
A2 and A3 use name variants that we verify independently against the source. For A2, we substitute the exact localized names recorded in raw OSM \textit{name:*} fields. For A3, we use verified official names or aliases from fields such as \textit{official\_name}, \textit{int\_name}, \textit{alt\_name}, \textit{loc\_name}, and \textit{short\_name}. Both tasks exclude synthetic translations, transliterations, rewritten names, and fabricated aliases.

Bench-N contains two geographic-reasoning tasks, N1 and N2, with 5,000 examples each.
N1 identifies a target from two to four verified clues, including at least two non-spatial facts, without revealing its name, full address, or coordinates, whereas N2 begins with a genuine shared-name group and provides only the ambiguous name together with a positive type or usage constraint for disambiguation.
For N1, the builder first verifies the OSM--Wikidata entity mapping and excludes ambiguous mappings. It then extracts frozen claims such as entity type, inception or opening date, founder, and architectural style, and renders them with fixed templates. Verified OSM feature types may provide an additional non-spatial clue. Facts may be shared by multiple entities, so each fact need not uniquely identify the target on its own.
An inverted index maps each fact to all entities satisfying it in the declared candidate domain. The builder prioritizes discriminative facts and intersects their postings, accepting a set of two to four clues only when the intersection contains exactly the target. The builder first selects at least two non-spatial clues and may then add at most one verified clue about the country. Redundant clues are removed while preserving uniqueness and the minimum clue count. Target names, full addresses, coordinates, and hidden entity identifiers are excluded from the visible query.
For N2, normalized names are grouped to find genuine collisions containing at least two entities and at least two feature types. A target is eligible only when its type or use occurs exactly once in that shared-name group. A fixed template combines the shared name with the corresponding positive intent, such as requesting the hotel among places called ``Central.'' The reference coordinate remains the frozen coordinate of the uniquely matching entity.
A2, A3, N1, and N2 admit only source-verifiable names, facts, and entities.
After materialization, each benchmark undergoes independent structural, provenance, geometry, uniqueness, and quota checks.
All subsequently constructed SFT and GRPO datasets must exclude the benchmark targets and their declared leakage closures, including associated members and name variants, thereby maintaining strict separation between training and evaluation.

\myPara{Target Geometry Distribution.}
To characterize the entity types and sizes evaluated and inform the assessment of single-point coordinate representations, we report the geometry distribution of GeoMosaic-Bench in \cref{tab:target_geometry_distribution}.

Within each benchmark, we identify unique targets by the combination of OSM object type and numeric ID, counting an entity once even when it appears in multiple queries or task variants. We then read each target's frozen geometry, classify it as a point or area, and report the counts. For Polygon/MultiPolygon targets, we compute spherical areas from the frozen geometries in square meters and report their median. Point targets are counted separately and excluded from area statistics rather than assigned zero area, since a point record does not establish an entity's physical footprint.
\begin{table*}[!tp]
\centering
\small
\renewcommand{\arraystretch}{1.1}

\caption{\textbf{Target geometry distribution in the benchmarks. }Area statistics use square meters and include only area targets.}
\label{tab:target_geometry_distribution}

\begin{geotabular}{5}{lcccc}
\hline

\hline

\hline
\textbf{Benchmark} &\textbf{ Unique targets} & \textbf{Points} & \textbf{Areas} & \textbf{Area median} \\
\hline
Bench-C & 5,000 & 2,838 & 2,162 & 565.78 \\
Bench-A & 12,653 & 4,480 & 8,173 & 1,877.74 \\
Bench-N & 10,000 & 4,881 & 5,119 & 1,222.11 \\
\hline

\hline

\hline
\end{geotabular}
\end{table*}

\myPara{CRM and OCR Application Data.}\label{sec:application_data}
We collect real-world CRM records ~\cite{gleif2026,ukcompanieshouse2026} and OCR-processed documents ~\cite{Huang_2019,šimsa2023docilebenchmarkdocumentinformation} from two independent sources. Using seed 20260920, we sample 50 geocoded targets per IAR for each scenario, yielding 500 CRM and 500 OCR targets with no shared entities. For each target, we retain a clean record and its corresponding noisy record with the same verified reference coordinate, resulting in 1,000 inputs per scenario.
For CRM, we export canonical address fields to CSV columns such as \textit{location\_name}, \textit{country}, \textit{locality}, \textit{street}, and \textit{address}, alongside the auxiliary fields. The clean query uses the complete canonical address, whereas the noisy query uses the same auxiliary-field content.
For OCR, we place the data into the same multiline shipping-address template, with labels such as \textit{SHIP TO}, \textit{COUNTRY}, \textit{LOCALITY}, \textit{STREET}, and \textit{DESTINATION}. Clean inputs contain complete address fields, as in Bench-C, whereas noisy inputs contain A4-style fields with deterministic character-order, casing, whitespace, punctuation, abbreviation, and Unicode perturbations. Both versions retain the same document labels and line breaks.
We focus the CRM/OCR experiments on application-level comparisons with commercial APIs, since frontier models are already evaluated for related noise robustness on A4/A5.
\subsection{More Cases}

\begin{figure*}[!tp]
\centering
\includegraphics[width=0.95\textwidth,height=0.86\textheight,keepaspectratio]{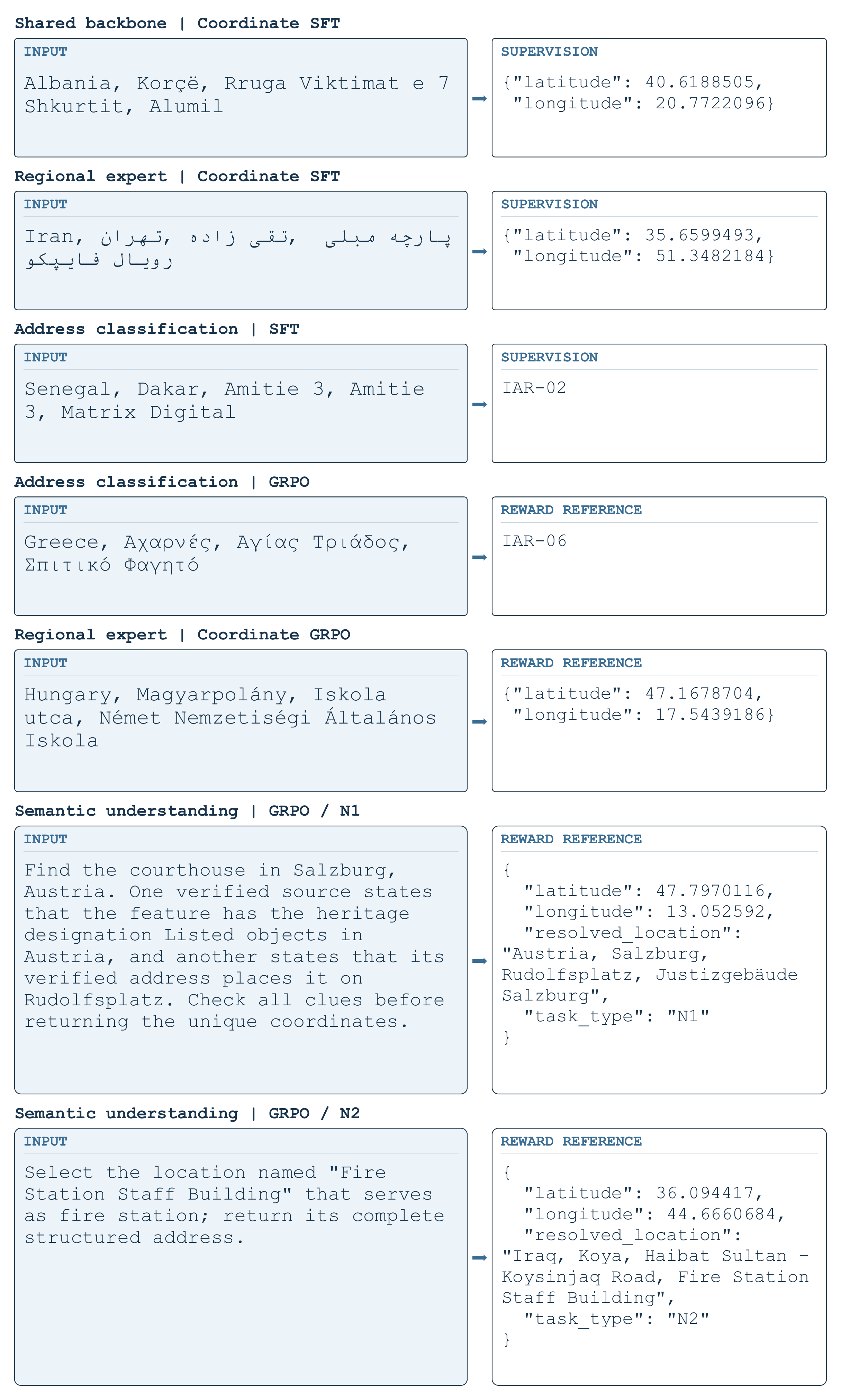}
\caption{\textbf{More Cases of GeoMosaic.}}
\label{fig:datacase_1}
\end{figure*}

\begin{figure*}[!tp]
\centering
\includegraphics[width=0.95\textwidth,height=0.86\textheight,keepaspectratio]{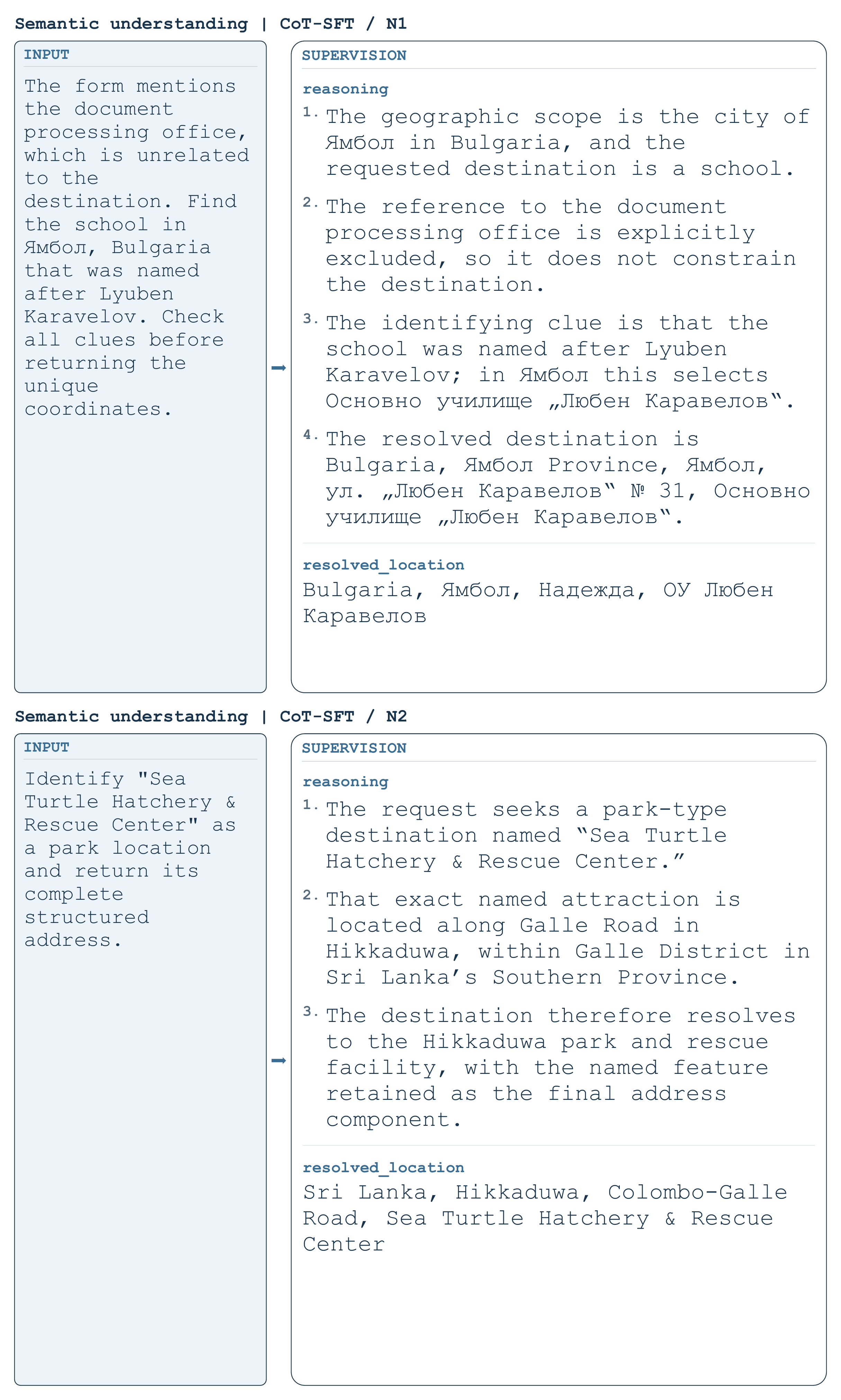}
\caption{\textbf{More Cases of GeoMosaic.}}
\label{fig:datacase_2}
\end{figure*}

\begin{figure*}[!tp]
\centering
\includegraphics[width=0.95\textwidth,height=0.86\textheight,keepaspectratio]{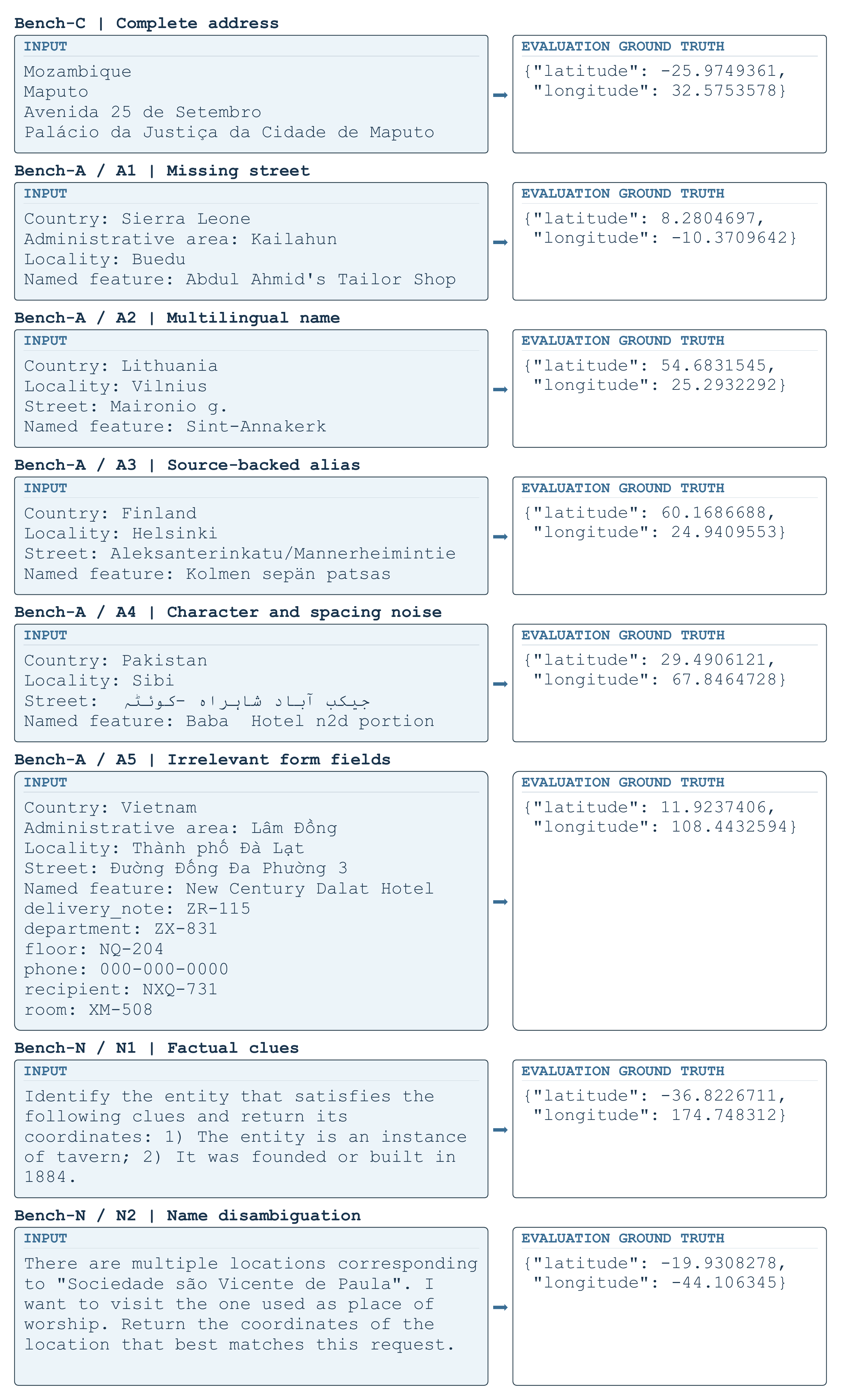}
\caption{\textbf{More Cases of GeoMosaic-Bench.}}
\label{fig:datacase_3}
\end{figure*}

\cref{fig:datacase_1} presents training examples from Shared Geocoding Backbone SFT, Regional Geocoding Experts SFT, and Regional Geocoding Experts GRPO. These datasets use complete structured addresses as model inputs and coordinates as supervision or reward targets. Regional data are further partitioned by IAR to train distinct Regional Geocoding Experts. Address Classification Expert SFT and Address Classification Expert GRPO use the same type of address input but replace the coordinate target with a single partition label ranging from \textit{IAR-01} to \textit{IAR-10}. \cref{fig:datacase_2} presents examples from Semantic Understanding Expert SFT and Semantic Understanding Expert GRPO. Semantic Understanding Expert SFT is supervised using audited reasoning traces and canonical structured addresses, whereas Semantic Understanding Expert GRPO exposes only the query to the policy model and optimizes it according to the end-to-end geolocation result. \cref{fig:datacase_3} presents representative evaluation samples from the three components of GeoMosaic-Bench.

\begin{table*}[!tp]
    \centering
    \small
    \renewcommand{\arraystretch}{1.05}
    \caption{\textbf{Transfer matrix of the 10-partition experts.}
    Rows represent deployed experts and columns represent true IARs. Each cell reports the mean
    $\log(1+d_{\mathrm{Hav}})$ on a 1,000-row diagnostic subset with 100 samples
    per IAR. Lower values indicate smaller errors. The diagonal entries in bold show each expert’s performance on its own IAR.}
    \label{tab:iar10_transfer_matrix}
    \begin{geotabular}{11}{lrrrrrrrrrr}
        \toprule
        \textbf{Expert / True} & \textbf{01} & \textbf{02} & \textbf{03} &
        \textbf{04} & \textbf{05} & \textbf{06} & \textbf{07} &
        \textbf{08} & \textbf{09} & \textbf{10} \\
        \midrule
        IAR-01 & \textbf{1.6370} & 3.5918 & 2.7432 & 2.3218 & 2.0990 & 1.6920 & 1.7922 & 1.7943 & 1.0842 & 2.0008 \\
        IAR-02 & 1.9677 & \textbf{2.2461} & 2.8198 & 2.3941 & 2.3091 & 1.7295 & 1.7758 & 1.8708 & 1.0030 & 2.1395 \\
        IAR-03 & 1.9662 & 3.6244 & \textbf{1.5914} & 2.3259 & 2.1513 & 1.7414 & 1.7873 & 1.7514 & 1.0418 & 2.0576 \\
        IAR-04 & 1.9255 & 3.6223 & 2.7123 & \textbf{2.2900} & 2.1185 & 1.7649 & 1.7768 & 1.8559 & 1.0440 & 2.0447 \\
        IAR-05 & 1.8598 & 3.6879 & 2.7153 & 2.3026 & \textbf{2.0045} & 1.7411 & 1.7704 & 1.8032 & 1.0286 & 2.0886 \\
        IAR-06 & 1.8962 & 3.7005 & 2.7633 & 2.3101 & 2.1351 & \textbf{1.6200} & 1.7521 & 1.7798 & 1.0479 & 2.0518 \\
        IAR-07 & 1.8785 & 3.6511 & 2.7380 & 2.2829 & 2.0948 & 1.6846 & \textbf{1.6546} & 1.7534 & 1.0424 & 1.9730 \\
        IAR-08 & 1.8584 & 3.5707 & 2.7845 & 2.3634 & 2.1009 & 1.7337 & 1.7856 & \textbf{1.5830} & 1.0391 & 2.0470 \\
        IAR-09 & 1.8933 & 3.7503 & 2.7473 & 2.3031 & 2.1601 & 1.7385 & 1.7343 & 1.7824 & \textbf{0.9239} & 2.0794 \\
        IAR-10 & 1.8901 & 3.6614 & 2.7799 & 2.3476 & 2.0591 & 1.7452 & 1.7479 & 1.7573 & 1.0309 & \textbf{1.9205} \\
        \bottomrule
    \end{geotabular}
\end{table*}

\begin{table*}[!tp]
    \centering
    \small
    \renewcommand{\arraystretch}{1.1}
    \caption{\textbf{Inference efficiency.}}
    \label{tab:inference_efficiency}
    \begin{geotabular}{9}{lcccccccc}
        \hline

        \hline

        \hline
        \textbf{System}
        & \textbf{GPU}
        & \textbf{Prec.}
        & \makecell{\textbf{Samples}\\\textbf{/s}$\uparrow$}
        & \makecell{\textbf{Prompt}\\\textbf{tok./s}$\uparrow$}
        & \makecell{\textbf{Output}\\\textbf{tok./s}$\uparrow$}
        & \makecell{\textbf{Model mem.}\\\textbf{GiB/GPU}$\downarrow$}
        & \makecell{\textbf{GPU util.}\\\textbf{(\%) }$\uparrow$}
        & \makecell{\textbf{Peak BF16}\\\textbf{TFLOP/s}$\uparrow$} \\
        \midrule
        OpenCage & -- & -- & \textbf{11.67}
        & -- & -- & -- & -- & -- \\
        \hdashline
        \rowcolor[HTML]{fff5f4}
        \textbf{GeoExperts} & 4$\times$A40 & BF16 & 8.81
        & 10064.57 & 281.18 & 5.36 & 92 & 598.80 \\
        \hline

        \hline

        \hline
    \end{geotabular}
\end{table*}

\section{More Information About Training and Evaluation}

\subsection{Auxiliary rewards}\label{sec:auxiliary_rewards}

All GRPO experiments use a binary format reward with expert-specific output constraints.
Let $y$ denote the model output and $\mathcal{F}_e$ the set of valid outputs for expert $e \in \{\mathrm{RG}, \mathrm{AC}, \mathrm{SU}\}$.
The format reward is defined as
\begin{equation}
R_{\mathrm{fmt}}^{(e)}(y)
=
\mathbb{I}\!\left[y \in \mathcal{F}_e\right],
\end{equation}
where $\mathbb{I}[\cdot]$ is the indicator function, giving a reward of $1$ only when the output satisfies all format requirements for the expert and $0$ otherwise.
For the regional geocoding expert (RG), the output must be a valid JSON object containing exactly two fields, \textit{latitude} and \textit{longitude}, with no missing or additional fields.
Both values must be finite numbers, with latitude in $[-90,90]$ and longitude in $[-180,180]$.
The format reward weight is set to $0.2$.
For the address classification expert (AC), the output must be exactly one label from \textit{IAR-01} to \textit{IAR-10}, without explanations, JSON wrapping, or any other text.
The format reward weight is set to $0.1$.

For SU, the format reward requires a JSON object with exactly two fields.
The \textit{reasoning} field must list $2$--$5$ non-empty strings, and \textit{resolved\_location} must contain at least four comma-separated address components, all non-empty.
The auxiliary reward is
\begin{equation}
R_{\mathrm{aux}}^{(\mathrm{SU})}(y)
=
0.05\,R_{\mathrm{fmt}}^{(\mathrm{SU})}(y)
+
0.05\,R_{\mathrm{type}}(y).
\end{equation}
In the original training code, both terms used the same format check for N1 and N2, giving it a combined weight of $0.10$.
After the reported experiments, we revised $R_{\mathrm{type}}$ to read only \textit{resolved\_location} from the JSON object.
It returns $1$ if the value is a string containing a word other than a coordinate label or compass direction, and $0$ otherwise.
It ignores the reasoning trace, extra fields, and the number of address components.
For example, \textit{Seoul} scores $1$ for type and $0$ for format.

The SU prompt requests at least four address components. At inference time, the released parser discards empty components from \textit{resolved\_location} and forwards otherwise valid addresses to AC and RG even if only one to three components remain.

\subsection{Hyperparameter settings}

\myPara{Key Training Hyperparameters.} The key SFT and GRPO hyperparameters for the shared backbone and individual experts are listed in \cref{tab:geocoding_hyperparameters}.
These include learning rates, batch sizes, LoRA configurations, training budgets, and reward-related settings.

\myPara{Geometric Filtering and Balanced Sampling.}
Target entities are restricted to named OSM nodes and compact Polygon or MultiPolygon objects.
Point targets directly use their original OSM node coordinates.
Area targets are retained only if they satisfy the three conditions in \cref{eq:compact_area_screening}: an area no greater than $250{,}000\,\mathrm{m}^{2}$, an isoperimetric compactness of at least $0.15$, and a maximum distance of no more than $250\,\mathrm{m}$ from the interior representative point to any exterior vertex.
We define isoperimetric compactness as $4\pi A/P^{2}$, where $A$ and $P$ denote the area and perimeter of the target, respectively.
For each retained area target, we compute a deterministic spherical interior representative point as the coordinate ground truth, rather than using an unverified bounding-box center or vertex average.

\begingroup
\small
\setlength{\tabcolsep}{8pt}
\renewcommand{\arraystretch}{1.05}
\setlength{\LTcapwidth}{\linewidth}

\begin{longtable}{@{}>{\raggedright\arraybackslash}p{0.46\linewidth}
    >{\centering\arraybackslash}p{\dimexpr0.27\linewidth-2\tabcolsep\relax}
    >{\centering\arraybackslash}p{\dimexpr0.27\linewidth-2\tabcolsep\relax}@{}}
\caption{\textbf{Key training hyperparameters of GeoExperts.}
We use Qwen3.5-4B as the base model and report the regional SFT settings used in the partition-scaling experiments.
For GRPO, we report the LoRA rank and scaling parameter recorded in each released adapter configuration.
Effective batch sizes count examples for SFT and completions for GRPO.
A dash indicates that a setting does not apply.}
\label{tab:geocoding_hyperparameters} \\
\hline

\hline

\hline
\hypertarget{table.\thetable}{}\textbf{Hyperparameter} & \textbf{SFT} & \textbf{GRPO} \\
\hline
\endfirsthead

\multicolumn{3}{c}{\textbf{Table~\thetable{} continued}} \\
\hline
\textbf{Hyperparameter} & \textbf{SFT} & \textbf{GRPO} \\
\hline
\endhead

\hline
\multicolumn{3}{r}{\textit{Continued on the next page}} \\
\hline
\endfoot

\hline

\hline

\hline
\endlastfoot

\multicolumn{3}{c}{\textbf{Global Backbone (Full-parameter SFT)}} \\*
\hline
Learning rate & $1\times10^{-4}$ & --- \\
Effective batch size & 1,024 & --- \\
Training epochs & 1 & --- \\
LR schedule / warmup ratio & Cosine / 0.05 & --- \\
\hline

\multicolumn{3}{c}{\textbf{Regional Geocoding Experts}} \\*
\hline
Number of regional experts $K$ & 1, 5, 10, 20 & 10 \\
LoRA rank / scaling parameter $(r,\alpha)$ & 64 / 192 & 64 / 192 \\
Learning rate & $5\times10^{-5}$ & $1\times10^{-5}$ \\
Effective batch size & 128 & 64 \\
Training epochs & 4 & 1 \\
KL penalty coefficient $\beta$ & --- & 0.02 \\
\hline

\multicolumn{3}{c}{\textbf{Address Classification Expert}} \\*
\hline
LoRA rank / scaling parameter $(r,\alpha)$ & 128 / 256 & 128 / 256 \\
Learning rate & $1\times10^{-5}$ & $5\times10^{-6}$ \\
Effective batch size & 256 & 96 \\
Training epochs & 1 & 1 \\
KL penalty coefficient $\beta$ & --- & 0.05 \\
Sampling temperature & --- & 1.0 \\
Reward weights (format / exact IAR) & --- & 0.1 / 1.0 \\
\hline

\multicolumn{3}{c}{\textbf{Semantic Understanding Expert}} \\*
\hline
LoRA rank / scaling parameter $(r,\alpha)$ & 64 / 128 & 64 / 128 \\
Learning rate & $1\times10^{-4}$ & $2\times10^{-6}$ \\
Effective batch size & 128 & 112 \\
Training budget & 1 epoch & 2,143 steps \\
LR schedule / warmup ratio & Cosine / 0.05 & Cosine / 0.05 \\
KL penalty coefficient $\beta$ & --- & 0.05 \\
Reward weights (format / output type / distance) & --- & 0.05 / 0.05 / 0.90 \\
\hline
\multicolumn{3}{c}{\textbf{Shared Settings for Expert Adapters}} \\*
\hline
LoRA dropout & 0.05 & 0.05 \\
Completions per prompt $G$ & --- & 8 \\
Clipping thresholds $(\epsilon_{\mathrm{low}},\epsilon_{\mathrm{high}})$ & --- & (0.20, 0.28) \\

\end{longtable}
\endgroup

\subsection{Training and evaluation prompts}
\begin{figure*}[!tp]
\centering
\includegraphics[width=1\textwidth,height=0.86\textheight,keepaspectratio]{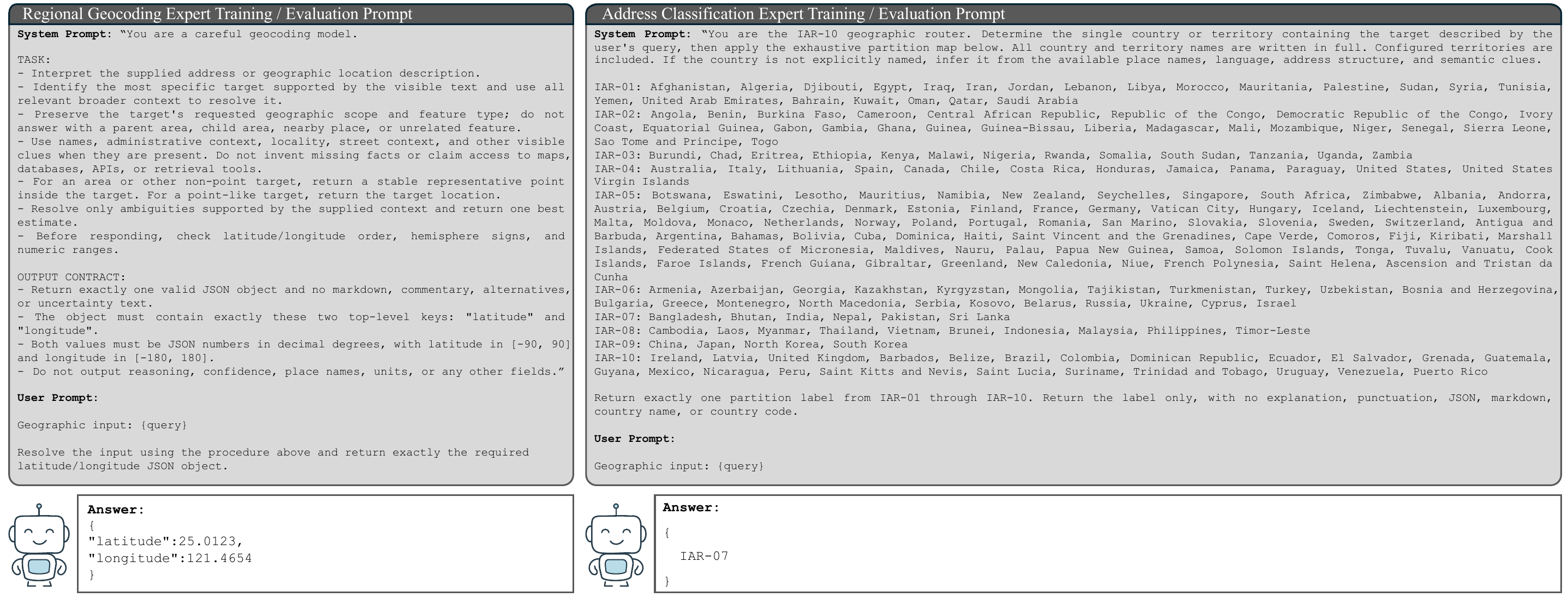}
\caption{Prompts for the RG and AC experts.}
\label{fig:prompt_1}
\end{figure*}

\begin{figure*}[!tp]
\centering
\includegraphics[width=1\textwidth,height=0.86\textheight,keepaspectratio]{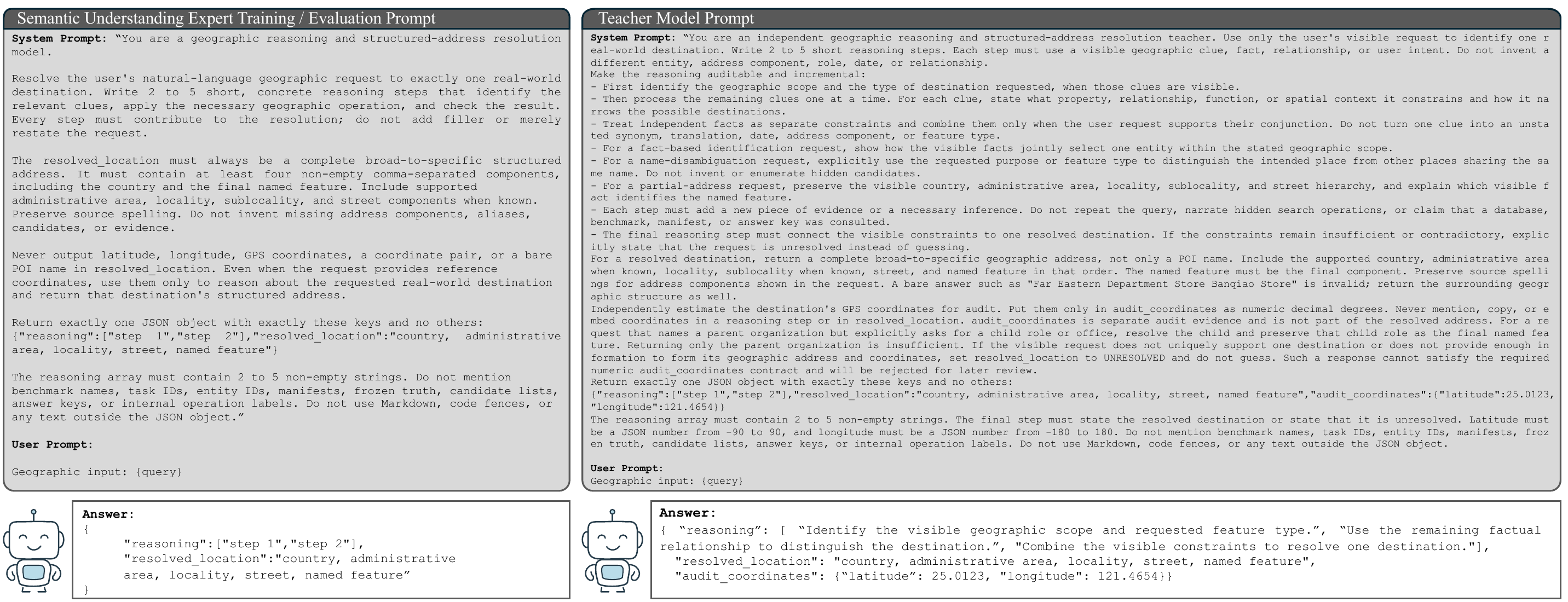}
\caption{Prompts for the SU expert and the teacher model.}
\label{fig:prompt_2}
\end{figure*}

We provide the prompt templates used for training and evaluation to specify each module's task instructions and output requirements.
The prompts for the regional geocoding and address classification experts are shown in \cref{fig:prompt_1}.
The prompts for the semantic understanding expert and the teacher model used to generate reasoning traces are shown in \cref{fig:prompt_2}.

\clearpage
\subsection{More Details about IARs}\label{sec:iar_details}

The IARs were defined at the country level by two human researchers after investigating each country's major languages, writing systems, administrative hierarchies, and address-naming conventions. The comparison considered multilingual place names and the organizational roles of cities, villages, and streets, distinguishing state- or province-oriented systems, locality--street-oriented systems, Arabic-script environments, multiscript Eurasian environments, and the hierarchical conventions of South, Southeast, and East Asia. Geographically nonadjacent countries may share an IAR when their address representations have common characteristics, whereas each country has exactly one assignment. The ten regimes' characteristics are summarized in \cref{tab:iar_characteristics}.
The hierarchies in the table describe broad logical organization. GeoMosaic serializes only verified fields according to its shared schema. Even in regimes where streets play a weaker role, a retained dataset example must still satisfy the required street-field check. Countries within an IAR can differ, and the grouping is an engineering choice whose specialization evidence and validation limits are discussed in the scaling analysis and transfer matrix.

\begingroup
\linespread{0.92}\small
\setlength{\tabcolsep}{4pt}
\renewcommand{\arraystretch}{1.0}
\setlength{\LTcapwidth}{\textwidth}
\captionsetup{skip=5pt}
\setlength{\LTpre}{6pt}
\setlength{\LTpost}{6pt}
\begin{longtable}{@{}>{\raggedright\arraybackslash}m{0.18\linewidth}
    m{\dimexpr0.82\linewidth-2\tabcolsep\relax}@{}}
\caption{\textbf{Main characteristics of the ten Institutional Address Regimes (IARs).}}
\label{tab:iar_characteristics} \\
\hline

\hline

\hline
\hypertarget{table.\thetable}{}\textbf{Regime} & \textbf{Features} \\
\hline
\endfirsthead
\multicolumn{2}{@{}c@{}}{\small\textbf{Table~\thetable{} continued}} \\
\hline

\hline

\hline
\textbf{Regime} & \textbf{Features} \\
\hline
\endhead
\hline
\multicolumn{2}{r@{}}{\textit{Continued on the next page}} \\
\endfoot
\hline

\hline

\hline
\endlastfoot
\textbf{IAR-01}
\newline Arabic-script area
&
{This regime primarily covers countries in which place names and addresses are written in Arabic or related scripts, including Arabic-, Persian-, and other related-script language environments. \newline\textbf{A common logical hierarchy is} country--province--city or locality--district or quarter--zone or block--street--named target.} \\
\addlinespace[4pt]

\textbf{IAR-02}
\newline African locality
&
This regime covers African address systems that rely strongly on named cities, towns, villages, settlements, and local communities. Addresses may use English, French, Portuguese, local languages, or combinations of these. \newline\textbf{A common logical hierarchy is} country--region or province--locality or village--street--named target. \\
\addlinespace[4pt]

\textbf{IAR-03}
\newline African district / ward hierarchy
&
{This regime emphasizes multilevel local administrative structures involving districts, counties and wards. Addresses may contain English, French, Arabic, Portuguese, or local-language names. \newline\textbf{A common logical hierarchy is} country--region or province--district or county--subdistrict or municipality--ward--locality or village--street--named target. Compared with IAR-02, this regime exhibits a more explicit district--ward nesting structure.} \\
\addlinespace[4pt]

\textbf{IAR-04}
\newline Latin-script state
&
This regime mainly covers Latin-script environments in which a state, province or administrative division has a prominent role in the address. Names may appear with official regional-language forms, or other variants. \newline\textbf{A common logical hierarchy is} country--state, province, or region--city or locality--district or sublocality--street--named target. \\
\addlinespace[4pt]

\textbf{IAR-05}
\newline Latin-script locality / street and island village
&
This regime mainly uses Latin-script names and covers two address patterns. \newline Addresses organized by locality and street typically follow the hierarchy country--region--locality--street--named target. On islands, addresses often follow the hierarchy country--island--village--named target, with little or no street information. \\
\addlinespace[4pt]

\textbf{IAR-06}
\newline Eurasian administrative
&
{This regime covers Latin, Cyrillic, Greek, Hebrew, and other Eurasian writing environments. \newline\textbf{A common logical hierarchy is} country--republic or province--district or rayon--municipality--city or locality--street--named target.} \\
\addlinespace[4pt]

\textbf{IAR-07}
\newline South Asian district
&
This regime covers South Asian address environments. Addresses may use English, Latin transliterations, or local scripts, and the same place may have several spellings. \newline\textbf{A common logical hierarchy is} country--state or province--district--subdistrict--municipality--ward--village--street--named target. \\
\addlinespace[4pt]

\textbf{IAR-08}
\newline Southeast Asian district
&
{This regime includes Latin-based national orthographies as well as Khmer, Lao, Myanmar, Thai, and other Southeast Asian scripts. \newline\textbf{A common logical hierarchy is} country--province or state--city--district--subdistrict--ward or village--street--named target. Although this regime shares labels such as province, district, and ward with IAR-07, the local meanings and ordering conventions of these units differ.} \\
\addlinespace[4pt]

\textbf{IAR-09}
\newline East Asian district
&
This regime covers Chinese, Japanese, and Korean writing environments. \newline\textbf{A common logical hierarchy is} country--province--city--county or district--town or ward--street or block--named target. \\
\addlinespace[4pt]

\textbf{IAR-10}
\newline Latin-script nested locality
&
{This regime primarily covers English-, Spanish-, Portuguese-, and other Latin-script address environments. \newline\textbf{A common logical hierarchy is} country--state, province, or department--city or locality--sublocality or barrio--street--named target. This regime relies more heavily on subdivisions within a locality than IAR-04, which emphasizes provinces. It also uses sublocality or barrio names more often than IAR-05 to organize addresses and distinguish places with similar names.} \\

\end{longtable}
\endgroup

\subsection{Data-driven IAR Partitioning}\label{sec:data_driven}
As an alternative to the manually defined IARs, we derive a country-level $K=10$ partition solely from the fixed 200K coordinate-training rows. For each country, we aggregate the scripts, surface-form features, and character-trigram distributions of locality, street, and named-feature names. Their weights in the country-distance matrix are 0.45, 0.20, and 0.35, respectively. We use 32 seeded restarts of constrained $K$-medoids, require at least one country and 5,000 training rows per cluster, and cap each cluster at 30,000 rows. A greedy reassignment step enforces these row bounds while keeping countries intact. The ten cluster labels are assigned deterministically.

The comparison with manual method is reported in \cref{tab:manual_data_driven_k10}.

\section{Case Study}

\begin{figure*}[!tp]
\centering
\includegraphics[width=0.95\textwidth,height=0.86\textheight,keepaspectratio]{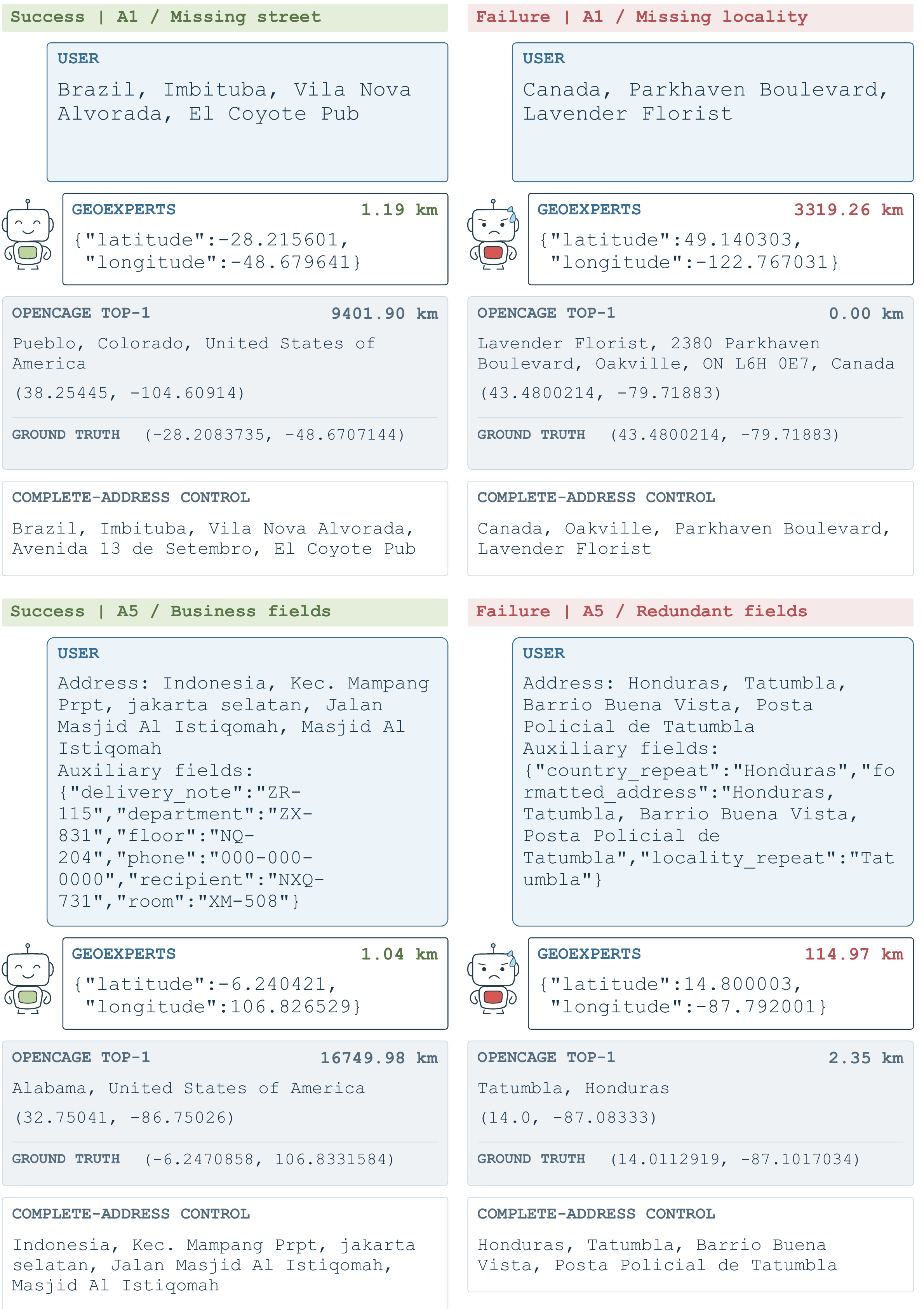}
\caption{\textbf{Typical and failure cases of Bench-A.}}
\label{fig:case_study_1}
\end{figure*}

\begin{figure*}[!tp]
\centering
\includegraphics[width=1\textwidth,height=0.86\textheight,keepaspectratio]{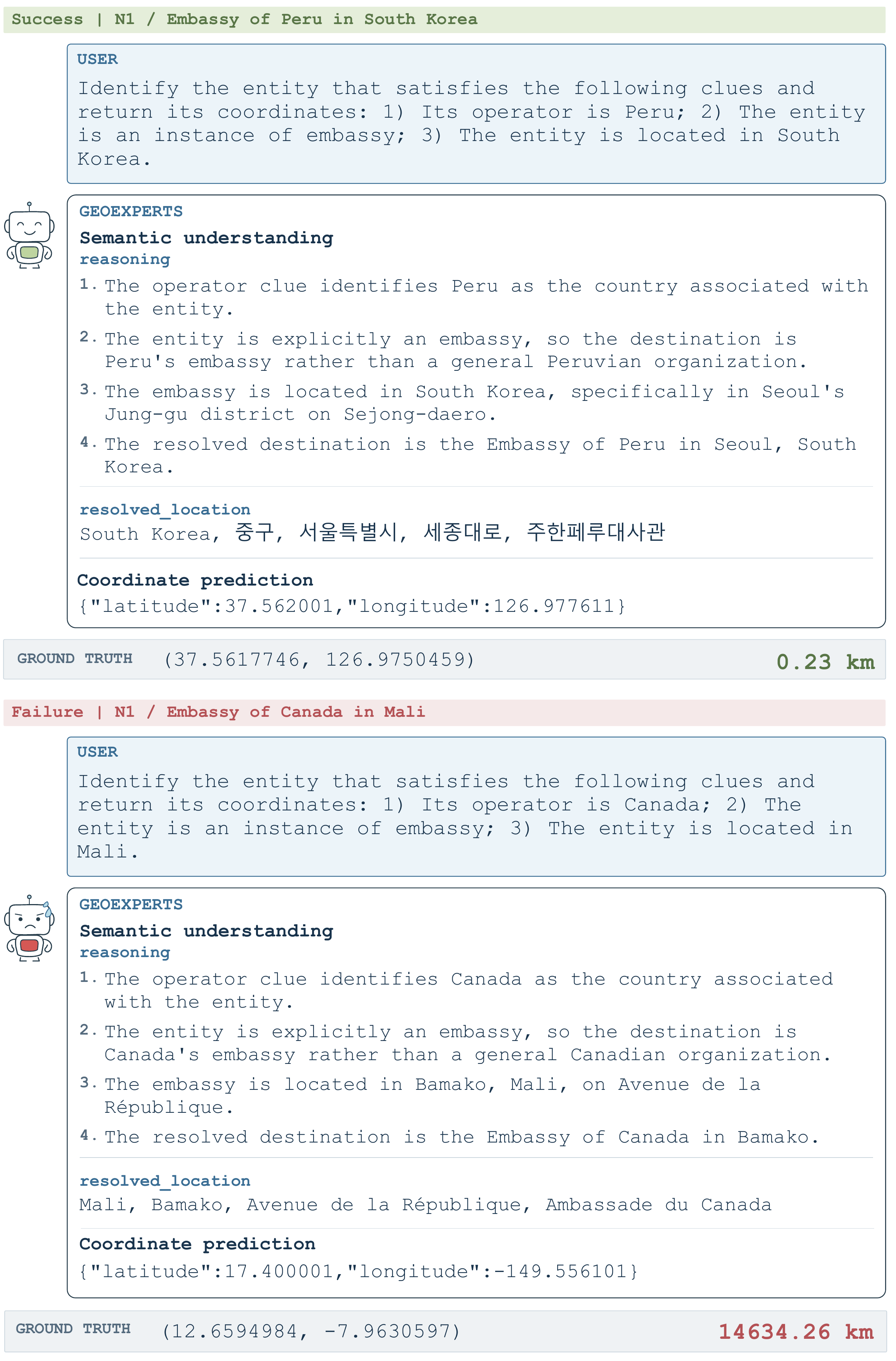}
\caption{\textbf{Typical and failure cases of Bench-N.}}
\label{fig:case_study_2}
\end{figure*}

\cref{fig:case_study_1} and \cref{fig:case_study_2} present representative success and failure cases of GeoExperts on Bench-A and Bench-N, respectively.
The successful cases in \cref{fig:case_study_1} show that, even when the street field is missing or irrelevant business-form fields are added, GeoExperts can still localize the target by combining the country, locality, street context, and named-feature information.
The failure cases, however, reveal that the model remains sensitive to certain input variations.
\cref{fig:case_study_2} further illustrates the two-stage behavior of GeoExperts on geographic reasoning tasks.
The model can identify the Embassy of Peru in South Korea from the combined clues that the entity is operated by Peru, is an embassy, and is located in South Korea.
Nevertheless, the failure cases show that even when the model generates the correct structured address, substantial errors may still occur during the subsequent address-to-coordinate conversion stage.

\noindent\textbf{Additional Bench-N examples.}
To examine the two-stage behavior illustrated in \cref{fig:case_study_2} in greater detail, \cref{tab:benchn_qualitative_examples} presents five additional N1/N2 cases, including the original query, the semantic expert's recorded reasoning, the resolved address, the routing region, the final predicted coordinates, and the frozen target coordinates. The first two cases achieve localization errors below 1 km, demonstrating successful transitions from entity identification to coordinate prediction in these examples. The remaining three cases illustrate different ways in which this process can fail.

In the Cook Islands case, the reasoning correctly identifies the destination country, but the resolved address begins with the operator's country, New Zealand, and the final prediction is far from the target. In the second case, the semantic expert resolves the query to a Canadian theatre rather than the target entity in the United States. In the final case, the reasoning states that the destination cannot be uniquely resolved, yet the structured output specifies an address in Le Mans, resulting in an error of 500.59 km. These observations complement the preceding failure analysis: even a correct country or routing region does not guarantee successful entity disambiguation or fine-grained localization.

\clearpage
\begingroup
\small
\setlength{\tabcolsep}{4pt}
\renewcommand{\arraystretch}{1.1}
\setlength{\LTcapwidth}{\textwidth}
\captionsetup{skip=5pt}
\begin{longtable}{@{}
>{\RaggedRight\arraybackslash}p{\dimexpr0.28\textwidth-1.5\tabcolsep\relax}
>{\RaggedRight\arraybackslash}p{\dimexpr0.32\textwidth-1.5\tabcolsep\relax}
>{\RaggedRight\arraybackslash}p{\dimexpr0.25\textwidth-1.5\tabcolsep\relax}
>{\RaggedRight\arraybackslash}p{\dimexpr0.15\textwidth-1.5\tabcolsep\relax}
@{}}
\caption{\textbf{Additional GeoExperts examples on Bench-N.}}\label{tab:benchn_qualitative_examples}\\
\hline

\hline

\hline
\hypertarget{table.\thetable}{}\textbf{Input} & \textbf{Reasoning} & \textbf{Output} & \textbf{Ground truth} \\
\hline
\endfirsthead
\multicolumn{4}{@{}c@{}}{\small\textbf{Table~\thetable{} continued}}\\
\hline

\hline

\hline
\textbf{Input} & \textbf{Reasoning} & \textbf{Output} & \textbf{Ground truth} \\
\hline
\endhead
\hline
\multicolumn{4}{r@{}}{\textit{Continued on the next page}} \\
\endfoot
\hline

\hline

\hline
\endlastfoot
\textbf{N1 success.}\newline Identify the entity that satisfies the following clues and return its coordinates:\newline 1) Its operator is India;\newline 2) The entity is an instance of high commission;\newline 3) The entity is located in Kenya.
& The operator clue identifies India as the country associated with the entity. The entity is explicitly described as a high commission, so the destination is India's high commission rather than a general embassy. The location clue places the high commission in Kenya, in Nairobi. The resolved destination is the High Commission of India in Nairobi, Kenya.
& \textbf{Resolved location:} Kenya, Nairobi, Moi Avenue, Embassy of India.\newline\textbf{Route:} IAR-03.\newline\textbf{Latitude:} $-1.284006$.\newline\textbf{Longitude:} $36.825071$.\newline\textbf{Error:} 0.50 km.
& Kenya.\newline\textbf{Latitude:} $-1.2883634$.\newline\textbf{Longitude:} $36.8260353$. \\
\addlinespace[5pt]
\textbf{N2 success.}\newline There are multiple locations corresponding to ``Vaudreuil''. I want to visit the one used as railway or metro station. Return the coordinates of the location that best matches this request.
& The request identifies Vaudreuil as the locality and specifies that the destination is used as a railway or metro station. Vaudreuil-Dorion railway station is the matching station in Vaudreuil-Dorion, Québec, Canada. The resolved destination is Vaudreuil-Dorion railway station on Rue de la Gare.
& \textbf{Resolved location:} Canada, Québec, Vaudreuil-Dorion, Rue de la Gare, Vaudreuil-Dorion.\newline\textbf{Route:} IAR-04.\newline\textbf{Latitude:} $45.402302$.\newline\textbf{Longitude:} $-74.046731$.\newline\textbf{Error:} 0.49 km.
& Canada.\newline\textbf{Latitude:} $45.399407$.\newline\textbf{Longitude:} $-74.0514805$. \\
\addlinespace[5pt]
\textbf{N1 failure.}\newline Identify the entity that satisfies the following clues and return its coordinates:\newline 1) Its operator is New Zealand;\newline 2) The entity is an instance of high commission;\newline 3) The entity is located in Cook Islands.
& The operator clue identifies New Zealand as the country associated with the entity. The entity is explicitly described as a high commission, so the destination is New Zealand's high commission rather than a general embassy. The location clue places the high commission in Cook Islands, specifically in the capital town of Avarua. The resolved destination is the New Zealand High Commission in Avarua, Cook Islands.
& \textbf{Resolved location:} New Zealand, Cook Islands, Avarua, Avarua Road, New Zealand High Commission.\newline\textbf{Route:} IAR-05.\newline\textbf{Latitude:} $-36.346109$.\newline\textbf{Longitude:} $174.671201$.\newline\textbf{Error:} 2,990.48 km.
& Cook Islands.\newline\textbf{Latitude:} $-21.2069814$.\newline\textbf{Longitude:} $-159.7756264$. \\
\addlinespace[5pt]
\textbf{N2 failure.}\newline There are multiple locations corresponding to ``3Ten''. I want to visit the one used as theatre. Return the coordinates of the location that best matches this request.
& The request identifies 3Ten as a venue used as a theatre, distinguishing it from other locations with the same name. The theatre venue is in the 3Ten complex on 3rd Avenue in downtown Vancouver, British Columbia, Canada. The resolved destination is 3Ten Theatre at 303 3rd Avenue, Vancouver, British Columbia, Canada.
& \textbf{Resolved location:} Canada, British Columbia, Vancouver, 3rd Avenue, 3Ten.\newline\textbf{Route:} IAR-04.\newline\textbf{Latitude:} $49.276001$.\newline\textbf{Longitude:} $-123.120001$.\newline\textbf{Error:} 3,000.91 km.
& United States.\newline\textbf{Latitude:} $30.2653101$.\newline\textbf{Longitude:} $-97.7471716$. \\
\addlinespace[5pt]
\textbf{N2 failure.}\newline There are multiple locations corresponding to ``École maternelle Publique Marie Curie''. I want to visit the one used as school. Return the coordinates of the location that best matches this request.
& The request identifies a school named École maternelle Publique Marie Curie but does not provide a city, street, or other distinguishing geographic clue. Because multiple locations match the name, one destination cannot be uniquely resolved from the visible request alone. The destination is unresolved.
& \textbf{Resolved location:} France, Le Mans, Rue de la Mairie, École maternelle Marie Curie.\newline\textbf{Route:} IAR-05.\newline\textbf{Latitude:} $48.000001$.\newline\textbf{Longitude:} $0.148091$.\newline\textbf{Error:} 500.59 km.
& France.\newline\textbf{Latitude:} $48.0751131$.\newline\textbf{Longitude:} $6.8822349$. \\
\end{longtable}
\endgroup

\clearpage
\section{Discussion}

\subsection{Methodological Contribution and Scope}
Our contribution lies in how we combine semantic parsing, classification, and low-rank adaptation to handle diverse address conventions worldwide.
The semantic expert converts natural-language queries into structured addresses. Both these addresses and those supplied directly by users pass through the same classifier, which selects a regional LoRA adapter for the shared language model.
The model then predicts coordinates without consulting map APIs or external geographic databases.
We evaluate the contribution of each component on complete addresses, address variants, and natural-language queries.

\subsection{Limitations}
GeoMosaic's geographic coverage and annotation quality are partly influenced by its open data sources, and the current evaluation could better represent real user queries and low-resource regions.
GeoExperts may be affected by routing and semantic parsing errors when handling complex inputs, while adapting to changing geographic information requires ongoing updates to both data and models.

\subsection{Broader Impacts}

GeoExperts offers a viable approach to geocoding without online geographic retrieval, supporting offline map search, geographic data organization, and location services in resource-constrained environments.
Its shared backbone and regional adapters help reuse general geographic knowledge and adapt to regional address conventions at a low cost.
By jointly handling standard addresses, non-standard addresses, and natural-language location descriptions, GeoExperts improves support for diverse inputs.
For applications that can tolerate some location error, it offers a low-cost alternative to commercial geocoding APIs and may help make geographic information services more accessible.
In addition, local inference reduces the need to transmit address data to third-party services, helping protect user privacy.
At the same time, this technology carries potential risks of misuse, such as inferring an individual's location from scattered textual clues or assisting unauthorized location inference and tracking.
Location errors and performance differences across regions and languages may also affect delivery services, public service coverage, and resource allocation.
These effects could disproportionately impact regions with limited geographic data coverage and the people living there.
Deployment should therefore include appropriate restrictions on improper uses of location inference, ongoing evaluation of location errors across regions and languages, and mechanisms for human review and correction.
For high-risk applications such as emergency response and healthcare, model outputs should be independently verified and should not serve as the sole basis for decisions.

\clearpage
{
\small
\bibliographystyle{ieee_fullname}
\bibliography{main}

@book{leidner2008toponym,
  title={Toponym resolution in text: Annotation, evaluation and applications of spatial grounding of place names},
  author={Leidner, Jochen L},
  year={2008},
  publisher={Universal-Publishers}
}

@inproceedings{speriosu2013text,
  title={Text-driven toponym resolution using indirect supervision},
  author={Speriosu, Michael and Baldridge, Jason},
  booktitle={Proceedings of the 51st Annual Meeting of the Association for Computational Linguistics (Volume 1: Long Papers)},
  pages={1466--1476},
  year={2013}
}

@inproceedings{kamalloo2018coherent,
  title={A coherent unsupervised model for toponym resolution},
  author={Kamalloo, Ehsan and Rafiei, Davood},
  booktitle={Proceedings of the 2018 world wide web conference},
  pages={1287--1296},
  year={2018}
}

@article{gritta2018s,
  title={What’s missing in geographical parsing?},
  author={Gritta, Milan and Pilehvar, Mohammad Taher and Limsopatham, Nut and Collier, Nigel},
  journal={Language Resources and Evaluation},
  volume={52},
  number={2},
  pages={603--623},
  year={2018},
  publisher={Springer}
}

@inproceedings{wing2011simple,
  title={Simple supervised document geolocation with geodesic grids},
  author={Wing, Benjamin and Baldridge, Jason},
  booktitle={Proceedings of the 49th annual meeting of the association for computational linguistics: Human language technologies},
  pages={955--964},
  year={2011}
}

@inproceedings{roller2012supervised,
  title={Supervised text-based geolocation using language models on an adaptive grid},
  author={Roller, Stephen and Speriosu, Michael and Rallapalli, Sarat and Wing, Benjamin and Baldridge, Jason},
  booktitle={Proceedings of the 2012 joint conference on empirical methods in natural language processing and computational natural language learning},
  pages={1500--1510},
  year={2012}
}

@inproceedings{wing2014hierarchical,
  title={Hierarchical discriminative classification for text-based geolocation},
  author={Wing, Benjamin and Baldridge, Jason},
  booktitle={Proceedings of the 2014 conference on empirical methods in natural language processing (EMNLP)},
  pages={336--348},
  year={2014}
}

@inproceedings{manvi2024geollm,
  title={Geollm: Extracting geospatial knowledge from large language models},
  author={Manvi, Rohin and Khanna, Samar and Mai, Gengchen and Burke, Marshall and Lobell, David and Ermon, Stefano},
  booktitle={International Conference on Learning Representations},
  volume={2024},
  pages={38791--38807},
  year={2024}
}

@inproceedings{li2023geolm,
  title={Geolm: Empowering language models for geospatially grounded language understanding},
  author={Li, Zekun and Zhou, Wenxuan and Chiang, Yao-Yi and Chen, Muhao},
  booktitle={Proceedings of the 2023 conference on empirical methods in natural language processing},
  pages={5227--5240},
  year={2023}
}

@inproceedings{cui2026reageo,
  title={ReaGeo: Reasoning-Enhanced End-to-End Geocoding with LLMs},
  author={Cui, Jian and Ren, Zhiyuan and Weng, Desheng and Zhao, Yongqi and Wenbin, Gong and Lei, Yu and Dong, Zhenning},
  booktitle={Findings of the Association for Computational Linguistics: ACL 2026},
  pages={28012--28023},
  year={2026}
}

@article{zhang2024geogpt,
  title={GeoGPT: An assistant for understanding and processing geospatial tasks},
  author={Zhang, Yifan and Wei, Cheng and He, Zhengting and Yu, Wenhao},
  journal={International Journal of Applied Earth Observation and Geoinformation},
  volume={131},
  pages={103976},
  year={2024},
  publisher={Elsevier}
}

@article{hu2021lora,
  title={Lora: Low-rank adaptation of large language models},
  author={Hu, Edward J and Shen, Yelong and Wallis, Phillip and Allen-Zhu, Zeyuan and Li, Yuanzhi and Wang, Shean and Wang, Lu and Chen, Weizhu},
  journal={arXiv preprint arXiv:2106.09685},
  year={2021}
}

@article{haklay2008openstreetmap,
  title={Openstreetmap: User-generated street maps},
  author={Haklay, Mordechai and Weber, Patrick},
  journal={IEEE Pervasive computing},
  volume={7},
  number={4},
  pages={12--18},
  year={2008},
  publisher={Ieee}
}

@misc{openaddresses,
  key = {OpenAddresses},
  title = {OpenAddresses},
  howpublished = {\url{https://openaddresses.io/}},
  note = {Accessed: 2026-9-20},
  year={2026}
}

@misc{geonames,
  key = {GeoNames},
  title = {GeoNames},
  howpublished = {\url{https://www.geonames.org/}},
  note = {Accessed: 2026-9-20},
  year={2026}
}

@misc{opencage,
  key = {OpenCage},
  title = {OpenCage},
  howpublished = {\url{https://opencagedata.com/}},
  note = {Accessed: 2026-9-20},
  year={2026}
}

@inproceedings{gaere2026messystreets,
  author    = {Edward Gaere and Florian von Wangenheim},
  title     = {{MESSY STREETS}: A Benchmark for Geocoding
               Real-World Addresses},
  booktitle = {Proceedings of the 34th ACM International
               Conference on Advances in Geographic Information
               Systems (SIGSPATIAL '26)},
  year      = {2026},
  publisher = {ACM},
  address   = {Riverside, CA, USA},
  doi       = {10.1145/3841645.3843362}
}

@inproceedings{lieberman2010geotagging,
  title={Geotagging with local lexicons to build indexes for textually-specified spatial data},
  author={Lieberman, Michael D and Samet, Hanan and Sankaranarayanan, Jagan},
  booktitle={2010 IEEE 26th international conference on data engineering (ICDE 2010)},
  pages={201--212},
  year={2010},
  organization={IEEE}
}

@misc{googlemaps2026,
    author = {{Google}},
    title  = {{Google Maps Platform: Geocoding API Overview}},
    year   = {2026},
    url    =
    {https://developers.google.com/maps/documentation/geocoding/overview},
    howpublished = {\url{https://developers.google.com/maps/documentation/geocoding/overview}},
    note   = {Accessed: 2026-09-21}
}

@misc{opencage2026,
    author = {{OpenCage}},
    title  = {{OpenCage Geocoding API Documentation}},
    year   = {2026},
    url    = {https://opencagedata.com/api},
    howpublished = {\url{https://opencagedata.com/api}},
    note   = {The year indicates when the undated documentation was accessed (2026-09-21)}
}

@misc{baidumaps2026,
    author = {{Baidu}},
    title  = {{Baidu Maps Open Platform: Geocoding API}},
    year   = {2026},
    url    =
    {https://lbsyun.baidu.com/docs/webapi?title=geocoding/guide/webservice-geocoding},
    howpublished = {\url{https://lbsyun.baidu.com/docs/webapi?title=geocoding/guide/webservice-geocoding}},
    note   = {In Chinese. Accessed: 2026-09-21}
}

@misc{amap2026,
    author = {{Amap}},
    title  = {{Amap Web Service API: Geocoding and Reverse Geocoding}},
    year   = {2026},
    url    = {https://lbs.amap.com/api/webservice/guide/api/georegeo},
    howpublished = {\url{https://lbs.amap.com/api/webservice/guide/api/georegeo}},
    note   = {In Chinese. Accessed: 2026-09-21}
}

@inproceedings{cohen2003comparison,
  title={A comparison of string distance metrics for name-matching tasks.},
  author={Cohen, William W and Ravikumar, Pradeep and Fienberg, Stephen E and others},
  booktitle={IIWeb},
  volume={3},
  note={No.~3},
  pages={73--78},
  year={2003}
}

@article{halterman2023mordecai,
  title={Mordecai 3: A neural geoparser and event geocoder},
  author={Halterman, Andrew},
  journal={arXiv preprint arXiv:2303.13675},
  year={2023}
}

@inproceedings{eisenstein2010latent,
  title={A latent variable model for geographic lexical variation},
  author={Eisenstein, Jacob and O’Connor, Brendan and Smith, Noah A and Xing, Eric},
  booktitle={Proceedings of the 2010 conference on empirical methods in natural language processing},
  pages={1277--1287},
  year={2010}
}

@misc{yassine2020leveraging,
    title={{Leveraging Subword Embeddings for Multinational Address Parsing}},
    author={Marouane Yassine and David Beauchemin and François Laviolette and Luc Lamontagne},
    year={2020},
    eprint={2006.16152},
    archivePrefix={arXiv}
}

@article{truong2026gpsbench,
  title={GPSBench: Do Large Language Models Understand GPS Coordinates?},
  author={Truong, Thinh Hung and Lau, Jey Han and Qi, Jianzhong},
  journal={arXiv preprint arXiv:2602.16105},
  year={2026}
}

@article{rodrigues2026geobenchllm,
  title={GeoBenchLLM: A Comprehensive Benchmark for Evaluating LLMs on Geo-Related Tasks},
  author={Rodrigues, Rodrigo Ferreira and Radouane, Karim and Moreno, Jose G and Tamine, Lynda},
  journal={arXiv preprint arXiv:2608.07411},
  year={2026}
}

@misc{gnaf2026,
    author = {{G-NAF}},
    title  = {{Geoscape Geocoded National Address File}},
    year   = {2026},
    url    = {https://data.gov.au/data/dataset/geocoded-national-address-file-g-naf},
    howpublished = {\url{https://data.gov.au/data/dataset/geocoded-national-address-file-g-naf}},
    note   = {Accessed: 2026-09-22}
}

@misc{labaseadressenationale2026,
    author = {{BAN}},
    title  = {{La Base Adresse Nationale}},
    year   = {2026},
    url    = {https://adresse.data.gouv.fr/},
    howpublished = {\url{https://adresse.data.gouv.fr/}},
    note   = {Accessed: 2026-09-22}
}

@misc{usaddress2026,
    author = {{parserator}},
    title  = {{U.S. address parser}},
    year   = {2026},
    url    = {https://parserator.us/usaddress/},
    howpublished = {\url{https://parserator.us/usaddress/}},
    note   = {Accessed: 2026-09-22}
}

@misc{deepparse2026,
    author = {{Deepparse}},
    title  = {{Deepparse: a library for parsing multinational street addresses}},
    year   = {2026},
    url    = {https://deepparse.org/},
    howpublished = {\url{https://deepparse.org/}},
    note   = {Accessed: 2026-09-22}
}

@article{guo2025deepseek,
  title={Deepseek-r1: Incentivizing reasoning capability in llms via reinforcement learning},
  author={Guo, Daya and Yang, Dejian and Zhang, Haowei and Song, Junxiao and Wang, Peiyi and Zhu, Qihao and Xu, Runxin and Zhang, Ruoyu and Ma, Shirong and Bi, Xiao and others},
  journal={arXiv preprint arXiv:2501.12948},
  year={2025}
}

@misc{openai2026gpt56,
  author       = {{OpenAI}},
  title        = {{GPT-5.6 System Card}},
  year         = {2026},
  month        = jul,
  url          = {https://deploymentsafety.openai.com/gpt-5-6},
  howpublished = {\url{https://deploymentsafety.openai.com/gpt-5-6}}
}

@misc{openstreetmap2026,
    author = {{OpenStreetMap}},
    title  = {{OpenStreetMap: an open-source geographic database}},
    year   = {2026},
    url    = {https://wiki.openstreetmap.org/wiki/Downloading_data},
    howpublished = {\url{https://wiki.openstreetmap.org/wiki/Downloading_data}},
    note   = {Accessed: 2026-09-22}
}

@inproceedings{zhang-bethard-2023-improving,
    title = "Improving Toponym Resolution with Better Candidate Generation, Transformer-based Reranking, and Two-Stage Resolution",
    author = "Zhang, Zeyu  and
      Bethard, Steven",
    editor = "Palmer, Alexis  and
      Camacho-collados, Jose",
    booktitle = "Proceedings of the 12th Joint Conference on Lexical and Computational Semantics (*{SEM} 2023)",
    month = jul,
    year = "2023",
    address = "Toronto, Canada",
    publisher = "Association for Computational Linguistics",
    url = "https://aclanthology.org/2023.starsem-1.6/",
    doi = "10.18653/v1/2023.starsem-1.6",
    pages = "48--60",
}

@misc{wikidata2026,
    author = {{Wikidata}},
    title  = {{Wikidata: an knowledge base}},
    year   = {2026},
    url    = {https://www.wikidata.org/wiki/Wikidata:Main_Page},
    howpublished = {\url{https://www.wikidata.org/wiki/Wikidata:Main_Page}},
    note   = {Accessed: 2026-09-24}
}

@misc{geofabrik2026,
    author = {{Geofabrik}},
    title  = {{Geofabrik: free geodata database}},
    year   = {2026},
    url    = {https://www.geofabrik.de/},
    howpublished = {\url{https://www.geofabrik.de/}},
    note   = {Accessed: 2026-09-24}
}

@misc{gleif2026,
    author = {{GLEIF}},
    title  = {{GLEIF: Global Legal Entity Identifier Foundation}},
    year   = {2026},
    url    = {https://www.gleif.org/en/lei-data/gleif-golden-copy/download-the-golden-copy},
    howpublished = {\url{https://www.gleif.org/en/lei-data/gleif-golden-copy/download-the-golden-copy}},
    note   = {Accessed: 2026-11-18}
}

@misc{šimsa2023docilebenchmarkdocumentinformation,
    title={DocILE Benchmark for Document Information Localization and Extraction}, 
    author={Štěpán Šimsa and Milan Šulc and Michal Uřičář and Yash Patel and Ahmed Hamdi and Matěj Kocián and Matyáš Skalický and Jiří Matas and Antoine Doucet and Mickaël Coustaty and Dimosthenis Karatzas},
    year={2023},
    eprint={2302.05658},
    archivePrefix={arXiv},
    primaryClass={cs.CL},
    url={https://arxiv.org/abs/2302.05658},
    howpublished = {\url{https://arxiv.org/abs/2302.05658}}, 
}

@inproceedings{Huang_2019,
   title={ICDAR2019 Competition on Scanned Receipt OCR and Information Extraction},
   url={http://dx.doi.org/10.1109/ICDAR.2019.00244},
   DOI={10.1109/icdar.2019.00244},
   booktitle={2019 International Conference on Document Analysis and Recognition (ICDAR)},
   publisher={IEEE},
   author={Huang, Zheng and Chen, Kai and He, Jianhua and Bai, Xiang and Karatzas, Dimosthenis and Lu, Shijian and Jawahar, C. V.},
   year={2019},
   month=sep, pages={1516–1520} }

@misc{ukcompanieshouse2026,
    author = {{UK Companies House}},
    title  = {{UK Companies House: Free Company Data Product
}},
    year   = {2026},
    url    = {https://download.companieshouse.gov.uk/en_output.html},
    howpublished = {\url{https://download.companieshouse.gov.uk/en_output.html}},
    note   = {Accessed: 2026-11-18}
}

@inproceedings{jin2026geoagent,
  author = {Jin, Modi and Zhang, Yiming and Sun, Boyuan and Zhang, Dingwen and Cheng, Ming-Ming and Hou, Qibin},
  title = {{GeoAgent}: Learning to Geolocate Everywhere with Reinforced Geographic Characteristics},
  booktitle = {Proceedings of the IEEE/CVF Conference on Computer Vision and Pattern Recognition},
  pages = {41352--41364},
  year = {2026}
}

@article{wang2026game408,
  author = {Wang, Jing and Jin, Modi and Chen, Shichao},
  title = {{Game408}: Deep Reasoning from Clues to Actions in Long-Horizon Narrative Game Worlds},
  journal = {arXiv preprint arXiv:2611.35460},
  year = {2026}
}

@article{jin2026stateweaver,
  author = {Jin, Modi and Zhang, Xuying and Guo, Yijing and Li, Haoran and Ma, Yanwen and Wang, Jing and Ge, Chenyu and Cheng, Ming-Ming and Huang, Haoyang},
  title = {{StateWeaver}: Multi-Agent Coordination of Story-State Transitions for Long-Horizon Video Generation},
  journal = {arXiv preprint arXiv:2611.34290},
  year = {2026}
}

@article{sun2025depthac,
  author = {Sun, Boyuan and Jin, Modi and Yin, Bowen and Hou, Qibin},
  title = {{Depth Anything at Any Condition}},
  journal = {arXiv preprint arXiv:2507.01634},
  year = {2025}
}

@article{guo2026pvgt,
  author = {Guo, Yijing and Shi, Yujiao and Zhang, Xuying and Jin, Modi and Li, Haoran and Ma, Yanwen and Cheng, Ming-Ming and Huang, Haoyang and Duan, Nan},
  title = {{PVGT}: Pixel-Aware Visual Geometry Transformer for Feed-Forward {3D} Reconstruction},
  journal = {arXiv preprint arXiv:2612.03790},
  year = {2026}
}

@article{sun2026gates,
  author = {Sun, Boyuan and Liu, Xin and Yin, Bo-Wen and Jin, Modi and Li, Derek and Dai, Bryan and Liu, Chi},
  title = {When Gates Block Context: Faint Visual Inputs in Multimodal Models},
  journal = {arXiv preprint arXiv:2612.15170},
  year = {2026}
}

@inproceedings{sun2026swim,
  author = {Sun, Boyuan and Yin, Bowen and Li, Yuanming and Wei, Xihan and Hou, Qibin},
  title = {See What {I} Mean: Aligning Vision and Language Representations for Video Fine-grained Object Understanding},
  booktitle = {Proceedings of the IEEE/CVF Conference on Computer Vision and Pattern Recognition},
  pages = {36814--36827},
  year = {2026}
}

@article{yang2025humanomniv2,
  author = {Yang, Qize and Yao, Shimin and Chen, Weixuan and Fu, Shenghao and Bai, Detao and Zhao, Jiaxing and Sun, Boyuan and Yin, Bowen and Wei, Xihan and Zhou, Jingren},
  title = {{HumanOmniV2}: From Understanding to Omni-Modal Reasoning with Context},
  journal = {arXiv preprint arXiv:2506.21277},
  year = {2025}
}

@article{bai2026agentsa1,
  author = {Bai, Lei and Cao, Zongsheng and Chen, Yang and Cui, Zhiyao and Du, Shangheng and Fan, Yue and Feng, Shiyang and Guo, Zijie and He, Haonan and He, Liang and others},
  title = {Scaling the Horizon, Not the Parameters: Reaching Trillion-Parameter Performance with a {35B} Agent},
  journal = {arXiv preprint arXiv:2606.30616},
  year = {2026}
}

@article{sail2026scientific,
  author = {{SAIL Model Team} and Sun, Boyuan and Dai, Bryan and Liu, Che and Liu, Chi and Li, Derek and Piao, Hongming and Chen, Mengzhuo and Wang, Xidong and Shu, Yan and Chen, Yinda and Zeng, Ziyang},
  title = {{SAIL}: Scientific Agentic Intelligence via a Science-Aware Loop},
  journal = {arXiv preprint arXiv:2610.11451},
  year = {2026}
}

@inproceedings{yin2026discprm,
  author = {Yin, Bo-Wen and Yang, Qize and Sun, Boyuan and Wei, Xihan and Hou, Qibin},
  title = {Discriminative Visual Process Rewards for Scaling Thinking at Test-Time with Images},
  booktitle = {Proceedings of the 43rd International Conference on Machine Learning},
  series = {Proceedings of Machine Learning Research},
  volume = {306},
  pages = {149224--149239},
  year = {2026}
}
}

\end{document}